\documentclass[10pt,letterpaper,onecolumn,noteaser,logo]{planarxiv}

\usepackage{amsmath,amsfonts,bm}

\def\eqref#1{equation~\ref{#1}}

\def\1{\bm{1}}

\DeclareMathAlphabet{\mathsfit}{\encodingdefault}{\sfdefault}{m}{sl}
\SetMathAlphabet{\mathsfit}{bold}{\encodingdefault}{\sfdefault}{bx}{n}

\usepackage{booktabs}
\usepackage{enumitem}
\usepackage{graphicx}
\usepackage{hyperref}
\usepackage{multirow}
\usepackage{tikz}
\usepackage{url}
\usepackage{fvextra}
\usepackage{microtype}
\usepackage[nospread,noshrink]{flushend}
\usetikzlibrary{arrows.meta,calc,fit,backgrounds}

\usepackage{wrapfig}
\usepackage{graphicx}
\usepackage{booktabs}

\title{Training Expressive Video Diffusion World Models from Scratch in Under 50 GPU Hours}

\authorblock{\normalfont\fontsize{11}{14}\selectfont
Jerry Xiong\qquad Ying Shen\qquad Ismini Lourentzou \\[3pt]
{\fontsize{9.5}{12}\selectfont University of Illinois Urbana-Champaign} \\[1pt]
{\fontsize{7.5}{10}\selectfont\texttt{\{jerryx5,ying22,lourent2\}@illinois.edu}}
}

\runningtitle{Training Expressive Video Diffusion World Models from Scratch in Under 50 GPU Hours}
\headerlogos{%
  \hfill
  \raisebox{-.5\height}{\includegraphics[height=21pt]{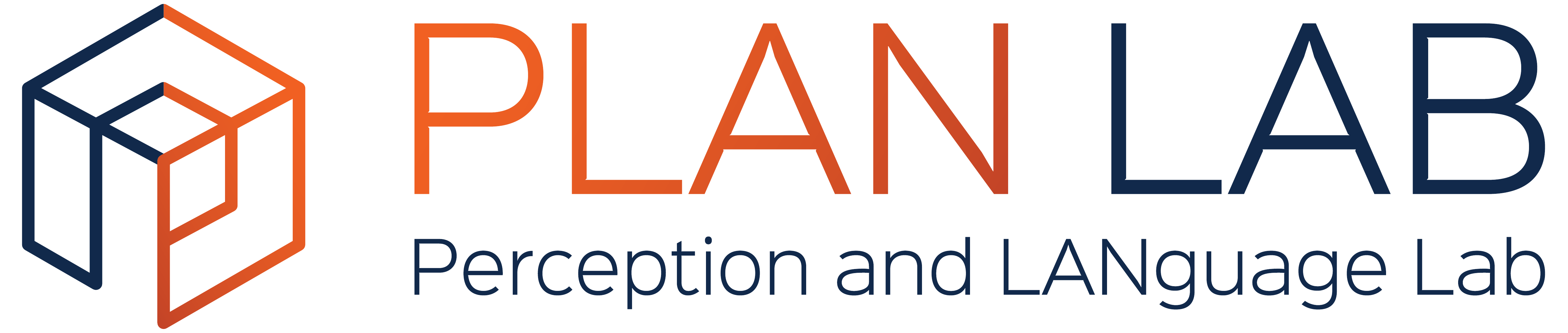}}%
  \hspace{8pt}%
  \raisebox{-.5\height}{\includegraphics[height=21pt]{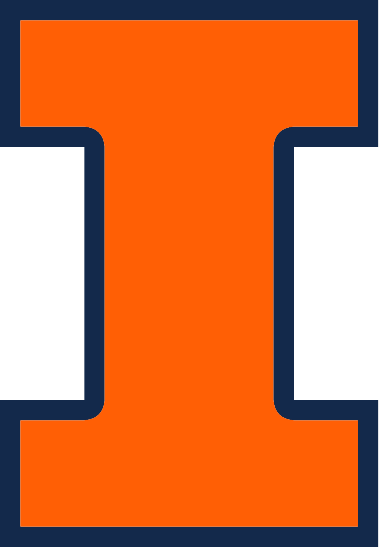}}}
\hypersetup{pdfauthor={Jerry Xiong, Ying Shen, Ismini Lourentzou}}

\newcommand{\WDDQTableStyle}{%
  \arrayrulecolor{IllinoisBlue!80!black}%
  \setlength{\heavyrulewidth}{0.8pt}%
  \setlength{\lightrulewidth}{0.3pt}}

\projecturl{http://plan-lab.github.io/wddq}
\paperlinks{\projectlinks}

\teaserposition{afterabstract}
\teaser{%
 \resizebox{\linewidth}{!}{\begin{minipage}{504pt}\centering
  \begingroup
\definecolor{paletteText}{HTML}{283A30}
\definecolor{palettePredictorText}{HTML}{25352A}
\definecolor{paletteDiffuserText}{HTML}{382B22}
\definecolor{paletteBadgeOne}{HTML}{25352A}
\definecolor{paletteBadgeTwo}{HTML}{25352A}
\definecolor{paletteBadgeThree}{HTML}{382B22}
\definecolor{palettePredictorArrow}{HTML}{557455}
\definecolor{paletteDiffuserArrow}{HTML}{9D623E}
\providecommand{\WDDQTeaserAssetPath}{example_rollouts/}
\definecolor{wtInk}{HTML}{283A30}
\definecolor{wtLine}{HTML}{B7B7BC}
\definecolor{wtBlue}{HTML}{9FB49B}
\definecolor{wtLavender}{HTML}{B8C99F}
\definecolor{wtPink}{HTML}{DEB89B}
\definecolor{wtGray}{HTML}{EAEAEA}
\newcommand{\WTFrame}[4]{%
  \begingroup
  \pgfmathtruncatemacro{\wtLeft}{224+640*#3}%
  \pgfmathtruncatemacro{\wtRight}{864+640*#3}%
  \pgfmathtruncatemacro{\wtBottom}{720-360*#2}%
  \pgfmathtruncatemacro{\wtTop}{1080-360*#2}%
  \edef\wtImage{\noexpand\includegraphics[viewport=\wtLeft\space\wtBottom\space\wtRight\space\wtTop,clip,width=#4pt]{\WDDQTeaserAssetPath #1}}\wtImage%
  \endgroup}
\tikzset{
 wt text/.style={inner sep=0pt,outer sep=0pt,text=black,font=\rmfamily\fontsize{8.7}{10}\selectfont},
 wt tiny/.style={wt text,font=\rmfamily\fontsize{7.5}{8.5}\selectfont},
 wt image/.style={inner sep=0pt,outer sep=0pt,anchor=north west},
 wt arrow/.style={-{Stealth[length=2.7pt,width=2pt]},draw=wtInk,line width=.45pt},
 wt block/.style={draw=wtInk,line width=.45pt,rounded corners=1pt,align=center,inner sep=2pt,outer sep=0pt,font=\rmfamily\fontsize{8.7}{10}\selectfont,text=black}
}

\definecolor{wtTeal}{HTML}{007A6C}

\definecolor{wtDeepBlue}{HTML}{638264}
\definecolor{wtDeepPurple}{HTML}{638264}
\definecolor{wtDeepPink}{HTML}{A86F4C}
\definecolor{wtActions}{HTML}{E8D9AD}
\tikzset{
 wt text/.append style={font=\sffamily\fontsize{8.7}{10}\selectfont},
 wt tiny/.append style={font=\sffamily\fontsize{7.4}{8.4}\selectfont},
 wt head/.style={wt text,font=\sffamily\bfseries\fontsize{9.5}{11}\selectfont},
 wt micro/.style={wt text,font=\sffamily\fontsize{7}{8}\selectfont}
}

\definecolor{mcForest}{HTML}{152B27}
\definecolor{mcStone}{HTML}{F6F2E8}
\definecolor{mcEdge}{HTML}{A3AD97}
\definecolor{mcGrass}{HTML}{819E62}
\definecolor{mcDirt}{HTML}{8C735A}
\definecolor{mcMint}{HTML}{C8E0B4}
\newcommand{\MCPanel}[2]{%
 \begin{scope}
 \clip (0,6)--(6,6)--(6,0)--(498,0)--(498,6)--(504,6)
 --(504,#1-6)--(498,#1-6)--(498,#1)--(6,#1)--(6,#1-6)--(0,#1-6)--cycle;
 \fill[#2] (0,0) rectangle (504,#1);
 \foreach \x in {8,24,...,488}{\foreach \y in {9,23}{%
   \pgfmathtruncatemacro{\v}{4+mod(\x*3+\y,5)}
   \fill[paletteText!\v!#2] (\x,\y) rectangle ++(8,5);
 }}
 \fill[mcDirt!65!#2] (0,4) rectangle (504,8);
 \foreach \x in {0,8,...,496}{%
   \pgfmathtruncatemacro{\v}{55+mod(\x*7,35)}
   \pgfmathtruncatemacro{\dy}{3+mod(\x,3)}
   \fill[mcGrass!\v!#2] (\x,0) rectangle ++(8,\dy);
 }
 \draw[paletteText!20!#2,line width=.55pt] (6,8)--(6,#1-6)--(498,#1-6);
 \draw[black!35!#2,line width=.55pt] (498,8)--(498,#1-6);
 \end{scope}
}

\newcommand{\MCFrame}[6]{%
 \fill[#6] (#1-2,#2-2) rectangle ++(#3+4,#3*9/16+4);
 \draw[#6!45!white,line width=.8pt] (#1-2,#2+#3*9/16+2)--(#1-2,#2-2)--(#1+#3+2,#2-2);
 \draw[#6!50!black,line width=.8pt] (#1+#3+2,#2-2)--(#1+#3+2,#2+#3*9/16+2)--(#1-2,#2+#3*9/16+2);
 \node[wt image] at (#1,#2) {\WTFrame{#4}{2}{#5}{#3}};
}

\newcommand{\MCModule}[6]{%
 \filldraw[fill=#5!68,draw=wtInk!50,line width=.45pt]
 (#1,#2)--(#1+6,#2-6)--(#1+#3+6,#2-6)--(#1+#3,#2)--cycle;
 \filldraw[fill=#5!60!wtInk,draw=wtInk!50,line width=.45pt]
 (#1+#3,#2)--(#1+#3+6,#2-6)--(#1+#3+6,#2+#4-6)--(#1+#3,#2+#4)--cycle;
 \filldraw[fill=#5,draw=wtInk!55,line width=.45pt] (#1,#2) rectangle ++(#3,#4);
 \def\mcGivenColor{#5}\def\mcMaskColor{wtLavender}
 \ifx\mcGivenColor\mcMaskColor
   \def\mcModuleText{palettePredictorText}
 \else\def\mcModuleText{paletteDiffuserText}\fi
 \node[wt head,text=\mcModuleText,align=center,font=\sffamily\bfseries\fontsize{8.3}{9.3}\selectfont] at (#1+#3/2,#2+16) {#6};
 \foreach \u in {0,...,3}{\foreach \v in {0,1}{%
  \pgfmathtruncatemacro{\tone}{25+mod(\u*27+\v*33,65)}
  \def\mcCellBase{wtDeepPink}\def\mcGivenColor{#5}\def\mcMaskColor{wtLavender}
  \ifx\mcGivenColor\mcMaskColor
    \def\mcCellBase{wtDeepPurple}
    \pgfmathtruncatemacro{\mask}{mod(\u+\v,2)}
    \ifnum\mask=0\relax\def\tone{7}\else\def\tone{65}\fi
  \fi
  \filldraw[fill=\mcCellBase!\tone!white,draw=white,line width=.3pt]
    (#1+5+\u*8,#2+35+\v*7) rectangle ++(7,6);
 }}
}

\begin{tikzpicture}[x=1pt,y=-1pt,line cap=round,line join=round]
\path[use as bounding box] (0,0) rectangle (504,258);
\MCPanel{258}{mcStone}
\foreach \px/\n/\col in {12/1/wtBlue,192/2/wtLavender,368/3/wtPink}{%
 \fill[\col] (\px,14) rectangle ++(13,13);
 \ifnum\n=1\def\mcBadgeInk{paletteBadgeOne}\else
   \ifnum\n=2\def\mcBadgeInk{paletteBadgeTwo}\else
   \def\mcBadgeInk{paletteBadgeThree}\fi\fi
 \node[wt head,text=\mcBadgeInk] at (\px+6.5,20.5) {\n};
}
\node[wt head,text=paletteText,anchor=west,font=\sffamily\bfseries\fontsize{9}{11}\selectfont] at (31,21) {Compress video};
\node[wt head,text=paletteText,anchor=west,font=\sffamily\bfseries\fontsize{9}{11}\selectfont] at (211,21) {Predict + diffuse};
\node[wt head,text=paletteText,anchor=west,font=\sffamily\bfseries\fontsize{9}{11}\selectfont] at (387,21) {Generate pixels};
\shade[left color=wtBlue!22!mcStone,right color=wtBlue!68!mcStone]
 (102,51)..controls(146,57)and(163,105)..(194,112)
 --(194,155)..controls(162,163)and(145,210)..(102,219)--cycle;
\shade[left color=wtPink!68!mcStone,right color=wtPink!22!mcStone]
 (313,112)..controls(344,105)and(362,57)..(402,51)
 --(402,219)..controls(361,210)and(344,163)..(313,155)--cycle;
\foreach \yy/\end in {63/117,93/126,132/136,174/146,207/152}{%
 \draw[wtBlue!55!mcStone,line width=.4pt] (102,\yy)..controls(148,\yy)and(166,\end)..(194,\end);
 \draw[wtPink!55!mcStone,line width=.4pt] (313,\end)..controls(341,\end)and(361,\yy)..(402,\yy);
}
\foreach \y/\c in {51/0,110/1,169/2}{\MCFrame{12}{\y}{90}{teaser_B_03458_4289.png}{\c}{mcEdge}}
\foreach \y/\c in {51/4,110/5,169/6}{\MCFrame{402}{\y}{90}{teaser_B_03458_4289.png}{\c}{mcEdge}}
\node[wt tiny,text=paletteText!80!mcStone,anchor=north west] at (12,35) {Video history};
\node[wt tiny,text=paletteText!80!mcStone,anchor=north east] at (492,35) {Generated continuation};
\node[wt text,text=paletteText,align=center] at (149,126) {Video\\encoder};
\node[wt tiny,text=paletteText!90!mcStone,anchor=north,align=center,
 font=\normalfont\sffamily\fontsize{7.4}{9.5}\selectfont] at (149,145)
 {$4\!\times$ temporal\enspace$\cdot$\enspace$32\!\times$ spatial\\32 latent channels};
\node[wt text,text=paletteText,align=center] at (355,135) {Causal\\decoder};
\MCModule{200}{112}{43}{54}{wtLavender}{Masked\\predictor}
\MCModule{264}{112}{43}{54}{wtPink}{Spatial\\diffuser}
\draw[wt arrow,draw=palettePredictorArrow,line width=.65pt] (194,137)--(198,137);
\draw[wt arrow,draw=paletteDiffuserArrow,line width=.65pt] (309,137)--(315,137);
\filldraw[fill=wtActions!85,draw=wtActions!55!black,line width=.4pt] (224,61) rectangle (286,79);
\draw[white,line width=.9pt] (225,78)--(225,62)--(285,62);
\node[wt text] at (255,70) {Actions};
\draw[wt arrow,draw=paletteText!75!mcStone] (238,80)..controls(227,88)and(222,95)..(222,105);
\draw[wt arrow,draw=paletteText!75!mcStone] (272,80)..controls(282,88)and(286,95)..(286,105);
\draw[wt arrow,draw=palettePredictorArrow,line width=.65pt]
 (244,138)--(253,138)--(253,178)--(286,178)--(286,167);
\draw[mcStone,line width=2.5pt] (263,178)--(269,178);
\draw[palettePredictorArrow,line width=.65pt] (264,174)--(264,182) (267,174)--(267,182);
\node[wt tiny,text=paletteText!85!mcStone,anchor=north] at (254,190) {detached prediction};
\draw[paletteText!22!mcStone,line width=.5pt] (12,230)--(492,230);
\node[wt text,text=paletteText,anchor=north,font=\sffamily\fontsize{9}{11}\selectfont] at (252,238)
 {From scratch in \textbf{$<50$ GPU hours}\quad$\cdot$\quad one GH200};

\foreach \xx/\yy/\seq in {12/51/1,12/110/2,12/169/3,402/51/4,402/110/5,402/169/6}{%
 \fill[paletteText,fill opacity=.9] (\xx+2,\yy+2) rectangle ++(9,9.8);
 \node[anchor=base west,inner sep=0pt,outer sep=0pt,text=white,
 font=\sffamily\bfseries\fontsize{6.2}{7.2}\selectfont] at (\xx+4.5,\yy+9.4) {\seq};
}
\foreach \xx in {57,447}{\foreach \yy in {104.6,163.6}{%
 \draw[paletteText,line width=.6pt] (\xx,\yy)--(\xx,\yy+1.3);
 \filldraw[fill=paletteText,draw=paletteText,line width=.25pt]
  (\xx-1.3,\yy+.65)--(\xx,\yy+2.4)--(\xx+1.3,\yy+.65)--cycle;
}}
\end{tikzpicture}\par\endgroup

 \end{minipage}}%
 \caption*{\textbf{From compressed video to generated pixels.} Actions condition masked prediction and spatial diffusion in a compact latent space, followed by causal pixel diffusion decoding. The predictor output is detached before conditioning the diffuser. Images are sampled original panels from one held-out rollout.}
}

\begin{document}

\begin{abstract}
    Autoregressive video diffusion has emerged as a promising approach for
    training expressive world models which can simulate complex interactions in
    dynamic environments. However, existing video diffusion models are typically
    highly expensive to train, which can often limit open-source research to
    fine-tuning of existing models or inference-time approaches with limited
    flexibility. In this work, we introduce WDDQ, a computationally efficient
    training recipe for a world model for Minecraft. In particular, we develop
    an autoencoder with a highly compressed latent space, a high-fidelity causal
    diffusion decoder, and a world model architecture combining an efficient
    masked predictor with a diffusion model that generates latent frames
    conditional on predictor outputs. Using this recipe, we train a world model
    that outperforms existing open-source models while training from scratch
    using less than 50 GPU hours. Unlike prior work, we accomplish this without
    distilling pretrained visual encoders, overfitting on specific scenes, or
    leveraging privileged information about 3D positions or geometry.
\end{abstract}
\maketitle
\makeatletter
\setlength{\@fptop}{0pt}
\setlength{\@dblfptop}{0pt}
\setlength{\@fpsep}{16pt}
\setlength{\@dblfpsep}{16pt}
\makeatother
\setlength{\parskip}{3pt plus 1pt minus 1pt}

\section{Introduction}

Understanding the dynamics of the world is a crucial capability for intelligent
agents to learn, plan, and achieve goals in complex environments.
Recently, video diffusion has emerged as a promising paradigm for training
high-fidelity, expressive world models~\citep{alonso2024diffusion,valevski2024diffusion,oasis2024,guo2025mineworld}.
However, video diffusion models can be highly expensive to
train.
For example, Open-Sora 2.0, a recent open-source video diffusion model,
was trained using over 99,800 H200 hours~\citep{zheng2025open}.
High training costs can increase the environmental footprint of model
development~\citep{strubell2019energy,patterson2021carbon,schwartz2020green} and
increase the barrier to entry for research outside of a few select organizations
with large compute
budgets~\citep{bommasani2021opportunities,whittaker2021steep}.

In this work, we introduce \textbf{WDDQ} (World Diffusion Done Quick), a
significantly improved recipe for training video diffusion world models. Using
this recipe, we produce an expressive world model for Minecraft that outperforms
existing open-source models while training from scratch using less than 50 hours
on a single GH200 GPU. Our recipe includes leveraging a highly diffusable latent
space by training a generative autoencoder with improved trade-offs between
reconstruction fidelity and latent compression. We also introduce several
improvements to a separable causal diffusion world model architecture, involving
efficient learning of temporal dynamics via a masked next-latent prediction
objective. Combined with tweaks and modernizations to various low-level
components of the architecture and optimizer, we show experimentally that this
recipe can produce models with high visual fidelity and strong controllability
via action conditioning compared to existing baselines. Notably, we achieve this
without leveraging representations from pretrained visual encoders (aside from
LPIPS loss used for autoencoder training), overfitting on specific scenes, or
leveraging privileged information about the underlying environment state or 3D
geometry. We hope that this recipe will help reinvigorate open-source research
in world modeling as well as provide broadly useful ideas and components for
improving the training efficiency of video diffusion models in general.

Our contributions can be summarized as follows:
\begin{itemize}[topsep=-2pt]
    \item We introduce \textbf{WDDQ}, a computationally efficient recipe for training
    expressive video diffusion world models from scratch in under 50 hours on a
    single GH200 GPU.

    \item We develop a highly compressed video autoencoder with $4{\times}$
    temporal downsampling, $32{\times}$ spatial downsampling, and 32 latent
    channels, paired with a causal diffusion decoder that preserves visual
    reconstruction fidelity.\looseness-1

    \item We design a separable world model architecture that decouples
    action-conditioned temporal prediction from next-frame diffusion,
    enabling masked predictor training which simultaneously improves
    training throughput and generation quality.

    \item We demonstrate that our world model outperforms existing open-weight
    Minecraft world models in terms of generation quality and action controllability,
    without distilling pretrained visual encoders, privileged simulator state, or
    scene-specific overfitting.
\end{itemize}

\section{Related Work}\label{sec:related_work}

\textbf{Video world models.}
Recently, world models have become a topic of interest in model-based
reinforcement learning and for building interactive
environments~\citep{hafner2023mastering,hafner2025training}. Recent,
high-fidelity world models forgo predicting explicit states, instead focusing on
action-conditioned video generation, producing rollouts directly in pixel
space~\citep{oasis2024,guo2025mineworld,alonso2024diffusion,valevski2024diffusion}.
Minecraft, a video game with open-world, procedurally generated environments and
long-horizon dynamics, has become an important testbed for world model research.
Open-weight Minecraft models such as Lucid-v1~\citep{hojel2024lucid},
Oasis~\citep{oasis2024}, and MineWorld~\citep{guo2025mineworld} demonstrate
impressive interactive generation, but face trade-offs in terms of
coherence, controllability, training cost, and inference throughput.
Meanwhile, some works demonstrate efficient training, but study only
the low-resolution ($128\times128$) and low-diversity TECO
Minecraft dataset which contains only swamp scenes \citep{po2025long,yan2023temporally}.
In this work, we target efficient from-scratch training for high-resolution
Minecraft world models, operating at $640{\times}360$ resolution across diverse
scenes without distilling pretrained visual encoders, overfitting to specific
scenes, or leveraging privileged simulator state.\looseness-1

\textbf{Latent video diffusion.}
Latent diffusion models reduce the cost of generative modeling by operating in
the compressed latent space of a pretrained
autoencoder~\citep{rombach2022high,podell2023sdxl,yang2024cogvideox,shen2026phantom}.
Large-scale video diffusion models such as
HunyuanVideo~\citep{kong2024hunyuanvideo} and Wan~\citep{wan2025wan},
often leverage highly spatially and temporally compressed latents to support
high-resolution video synthesis.
However, low-dimensional latents are often lossy representations of the
underlying pixels, resulting in imperfect reconstructions.
Recently, autoencoders with pixel diffusion decoders have been shown
to be capable of producing reconstructions with high visual
fidelity~\citep{chen2025diffusion,betker2023improving},
generating convincing low-level details absent in the latent space.
In this work, we develop an autoencoder designed specifically to improve the
efficiency of world model training, with higher spatial compression and
dimensionality reduction than existing works, while maintaining reasonable
fidelity via a pixel diffusion decoder trained to autoregressively decode video
frames conditional on latents.

\textbf{Efficient video architectures.}
Existing image diffusion works, such as \citet{zheng2023fast} and
\citet{krause2025tread}, leverage sparsity in order to improve training
efficiency. Meanwhile, in video diffusion, architectures that separately model
causality and diffusion have demonstrated efficiency improvements during
training and inference~\citep{bai2026causality}. For WDDQ, we develop a
video diffusion architecture that leverages the strengths of both approaches,
enabling memory-efficient masked training of a large predictor backbone while
maintaining strong generation fidelity with low-latency inference via a smaller
spatial-only
diffuser.

\section{Preliminaries}
Our world model parameterizes a generative model over frames via rectified flow
\citep{liu2022flow}. Given a sample $x^{(0)}$ from a dataset $\mathcal{D}$, a
noise sample $\varepsilon$ from isotropic Gaussian noise, and a noise level
(denoted with superscripts, reserving subscripts for video timesteps), we denote
\begin{equation}
    x \sim \mathcal{D},\qquad
    \varepsilon \sim \mathcal{N}(0, I),\qquad
    x^{(\sigma)} = (1 - \sigma) x + \sigma \varepsilon.
\end{equation}
$f_\theta$ is trained to predict
$\mathbb{E}[v^{(\sigma)} \mid x^{(\sigma)}]$, where $v^{(\sigma)} = \varepsilon -
x$, via a mean-squared-error (MSE) loss:
\begin{equation}
    \mathcal{L}(\theta) = \mathbb{E} \left[ \| f_\theta(x^{(\sigma)}, \sigma) - (\varepsilon - x) \|^2 \right].
\end{equation}
At inference time, a random noise vector $x^{\smash{(1)}} = \varepsilon$ is
sampled from isotropic Gaussian noise and iteratively mapped to a clean sample
$x^{\smash{(0)}}$ over the course of $K$ sampling steps, starting from a set
of $K + 1$ distinct boundary noise levels $\sigma_1, \ldots, \sigma_{K+1}$ with $\sigma_1 = 1, \sigma_{K+1}=0$.
With the standard deterministic Euler solver, the update step from noise level
$\sigma_i$ to $\sigma_{i+1}$ is given by
\begin{equation}
    x^{(\sigma_{i+1})} = x^{(\sigma_i)} + (\sigma_{i+1} - \sigma_{i}) f_\theta
    (x^{(\sigma_i)}, \sigma_i).
\end{equation}

\subsection{Autoencoder design}\label{sec:method_autoencoder}

\paragraph{Temporal compression.}
Compressing multiple input frames to a single latent frame is a common approach
used in autoencoders for video diffusion \citep{kong2024hunyuanvideo,
wan2025wan}. Temporal compression is desirable for several reasons.
It reduces the number of tokens used to encode any given video, increasing the
viable training and inference context lengths. For autoregressive world models,
temporal compression may have the potential to reduce inference-time error
accumulation by reducing the time horizon of autoregressive rollouts.

One may expect that autoencoders with temporal compression are incompatible
with low-latency interaction in world models, assuming that a full chunk of
actions must be available before the next chunk can be generated.
Supposing a temporal compression factor of $4\times$, if the next latent, $z_t$,
corresponds to frames $x_{t}$ through $x_{t+3}$, then action $a_{t+2}$
needs to be available in order to generate the full chunk of frames. Without
temporal compression, observation $x_{t}$ would typically be generated after
receiving action $a_{t-1}$, so there are 3 additional timesteps of latency
before the agent receives observation $x_{t}$ during interactive inference.

One way to prevent additional latency is by resampling the latent each time a
new action is received. However, when implemented naively---by resampling the
latent independently each time---frames within the same chunk may be inconsistent
with each other, particularly in stochastic or partially observable
environments. We find that a simple and effective mitigation is to initialize
the diffusion process from the same noise sample for each new observation within
a single chunk, i.e. starting the sampling process from the same
$z_t^{\smash{(1)}} = \varepsilon$ all four times that the latent $z_t$ is generated
while producing observations $x_{t}, \ldots, x_{t+3}$. 

Only the final resampled latent within each chunk is passed as context for
following chunks, and distinct initial noise samples are still used across
chunks, so this resampling strategy does not affect the distribution of the
sequence of latents observed by the world model itself. In other words, the
intermediate generated latents within each chunk only affect the intermediate
frames passed to the agent or downstream user, providing immediate observations,
while only the final latents within each chunk are committed to the world
model's context. Thus, the distribution of latents committed to context under
this resampling strategy is identical to the distribution of latents observed
under the naive strategy of only generating each latent after all actions
within a chunk are received.

\begin{figure*}[t]
    \centering
    \resizebox{0.95\linewidth}{!}{%
        \input{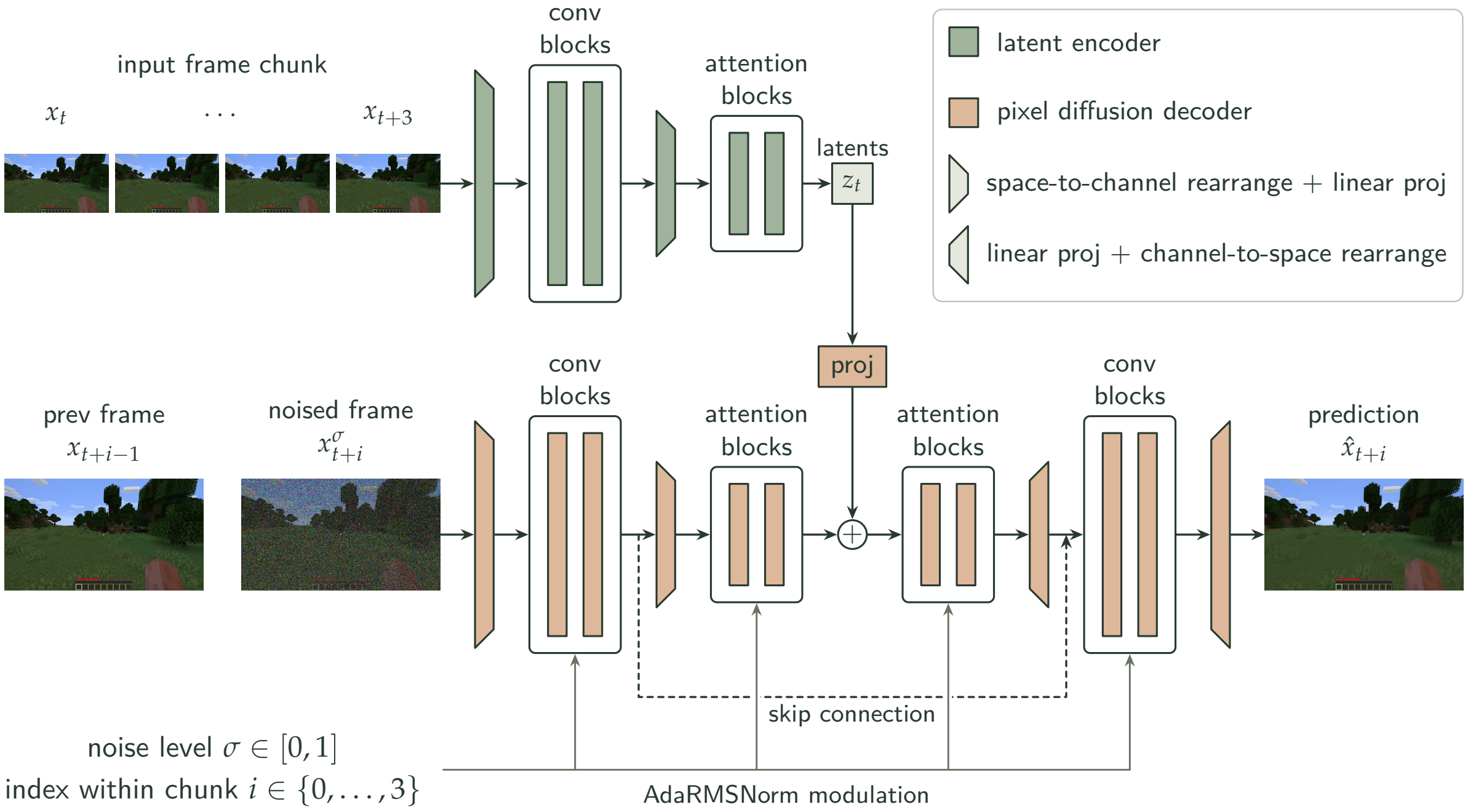}%
    }

    \caption{\textbf{Autoencoder architecture.} During
    training, the encoder deterministically produces a single latent frame
    $z_t$ given four input frames $x_{t}, \ldots, x_{t + 3}$. The decoder
    generates reconstructions via pixel diffusion, denoising frame $x_{t+i}$
    conditional on the latent $z_t$ as well as the previous frame $x_{t+i-1}$.
    The architecture of our pixel diffusion decoder is similar to HDiT
    \citep{crowson2024scalable}, and includes its own encoder (distinct from the
    latent encoder) for taking as input the clean previous frame and noised
    current frame, concatenated channelwise. (For clarity, only two levels of
    the hierarchy are shown, but our autoencoder contains four.)}
    \label{fig:autoencoder}
\end{figure*}

\textbf{Generative decoding.}
For the sake of improving diffusability and reducing the memory requirements of
world model training, we use a latent space with $4\times$
temporal compression and $32\times$ spatial compression. To enable
high-fidelity reconstructions, we parameterize the decoder itself as a diffusion
model, an approach previously shown to be effective for high-fidelity image
autoencoders \citep{chen2025diffusion, betker2023improving}. Although each
temporally compressed latent corresponds to multiple frames, since we already
regenerate the latent for each new action during interactive inference,
only a single frame decoded from the current latent is actually returned to the
agent/user at any given time. So, our diffusion decoder is trained to only
decode a single frame within the chunk rather than the entire frame chunk
simultaneously, reducing requirements on decoder capacity. An additional input
embedding, corresponding to the index of the current frame within the latent
chunk (ranging from 0 to 3), is used to modulate the decoder's output via
AdaRMSNorm (together with the embedding of the noise level, $\sigma$).\looseness-1

To avoid visible differences between generated low-level details from adjacent
frames, we additionally condition our diffusion decoder on the pixels of the
\emph{previous} frame by concatenating them to the noised image input. This previous
frame is provided as input both within chunks and across chunk boundaries. The
combined previous frame and current noised frame inputs to the decoder are
processed via a hierarchical encoder, architecturally similar to, but separate from,
the encoder used to produce latents. Skip connections within the decoder pass
representations at each resolution to the corresponding blocks in the
hierarchical upsampling layers used to decode the latent. The overall
architecture of our diffusion decoder is broadly similar to HDiT
\citep{crowson2024scalable}, albeit with fewer layers, with convolutions instead
of local neighborhood attention, and with small architectural tweaks such as
GGRoPE \citep{xiong2025ndrope} and 2D depthwise convolutions within the
attention blocks (similar to those used in~\citet{cai2022efficientvit}). In the decoder, latent
embeddings are injected at the lowest level of the hierarchy via a linear
projection. An overview of our autoencoder architecture is provided in
Figure~\ref{fig:autoencoder}. Similar to~\citet{chen2025diffusion}, we limit
latent capacity by normalizing the latents to unit root-mean-square (RMS)
magnitude along the channel dimension, then interpolating them with a random
amount of Gaussian noise. In particular, we sample a latent noise level $\tau$
from the shifted uniform distribution with shift $s=0.1$ and pass the noised
latent, $z_t^\tau$, as input to the decoder:
\begin{equation}
    \begin{gathered}
    z_t^\tau = (1 - \tau)z_t + \tau \varepsilon,\quad\varepsilon
    \sim \mathcal{N}(0, I),\\
    \tau = su / (1 + (s-1)u),\quad u \sim \mathcal{U}(0, 1).
    \end{gathered}
\end{equation}
Assuming a compression factor of $4\times$, our encoder $E$
produces a latent $z_t$ as a function of frames $x_t$ through $x_{t+3}$,
and our diffusion decoder $D$ produces a prediction for frame $t + i$ for $i \in \{0, \ldots, 3\}$
given the (corrupted) latent, the noised frame, the clean previous frame, and the noise level $\sigma$:
\[\begin{gathered}
z_t = E(x_t, \ldots, x_{t+3}),\\
\hat{x}^0_{t + i} = D(z_t^\tau, x^\sigma_{t + i}, x_{t + i - 1}, \sigma, i).
\end{gathered}\]
Similar to DiTo~\citep{chen2025diffusion}, the encoder and decoder are
trained end-to-end, minimizing a combined MSE loss and LPIPS loss weighted by
$\lambda_\text{LPIPS}$. Rather than computing latent per-channel normalization statistics
post hoc, we simply add a regularization term to encourage the latents to have
a per-channel mean of zero, denoted $\mathcal{L}_\text{reg}$ (details provided
in Appendix~\ref{app:ae}). The overall autoencoder objective can be written:
\begin{equation}
    \begin{aligned}
    \mathcal{L}_{\text{autoencoder}} ={}&
    \|\hat{x}^0_{t + i} - x_{t+i}\|_2^2
    + \lambda_\text{LPIPS}\;\text{LPIPS}(\hat{x}^0_{t + i}, x_{t+i})
    + \lambda_\text{reg}\; \mathcal{L}_\text{reg}.
    \end{aligned}
\end{equation}

\subsection{World model design}\label{sec:method_wm}
Our world model is parameterized as an autoregressive latent video diffusion
model with two components: a temporally causal, masked predictor and a
spatial-only next-frame diffuser.
We start from the idea that the majority of the information from past
observations useful for generating the next frame is likely to be encoded in the
conditional expectation of the next frame given those past observations. For
example, in static scenes, generally each part of the scene either has or has
not been observed in the past, thus making every pixel of the next observation
frame either known with certainty or essentially unknown. Based on this
intuition, we aim to structure our world model architecture such that it serves
to inpaint unknown portions of the next frame, conditional on known predicted
portions of the next frame.

In practice, we implement this idea by using a separable architecture with some
similarities to \citet{bai2026causality}. During training, the predictor takes
as input a history of past latents and produces an action-conditional prediction
of the next latent frame, trained via a typical MSE loss. The next-frame
diffuser parameterizes a rectified flow, taking as input the detached prediction
of the next latent, the noised next latent, and the current noise level and
outputting a velocity prediction for a single latent frame.
In our architecture, gradients from the diffusion model are not backpropagated
to the causal predictor; instead, the predictor is trained with only the
next-frame prediction objective. In principle, this can enable training the
predictor and diffuser separately, reducing peak memory usage and potentially
further improving training efficiency. However, for simplicity, and to make
results more directly comparable with baselines, we train the entire model in a single phase in our experiments.\looseness-1

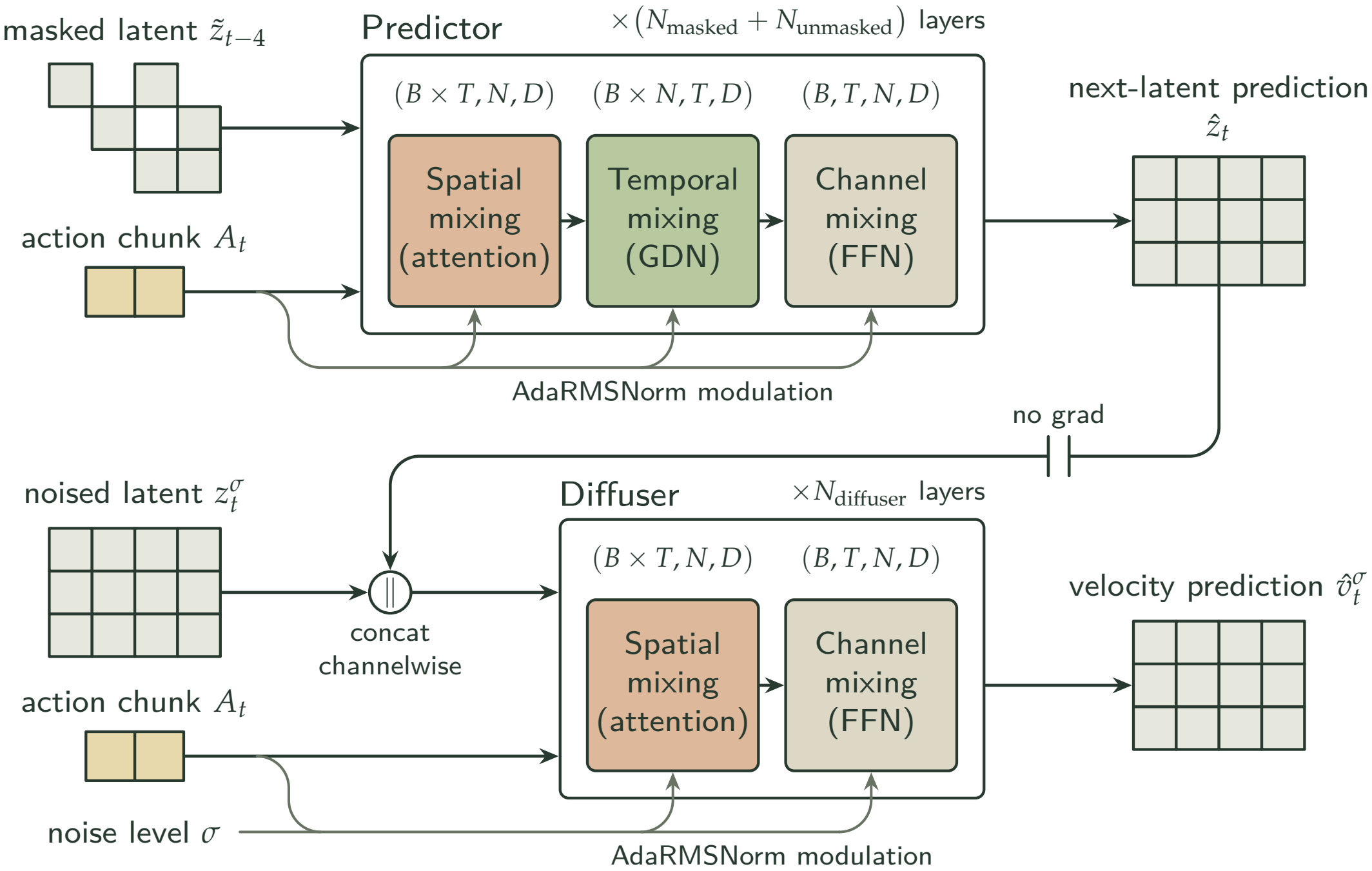
\begin{figure*}[t]
    \centering
    \resizebox{0.85\linewidth}{!}{%
        \begingroup%
\sffamily%
\definecolor{pdline}{HTML}{283A30}%
\definecolor{pdmodulation}{HTML}{687363}%
\definecolor{pdlatent}{HTML}{E7E8DD}%
\definecolor{pdaction}{HTML}{E8D9AD}%
\definecolor{pdspatial}{HTML}{DEB89B}%
\definecolor{pdtemporal}{HTML}{B8C99F}%
\definecolor{pdchannel}{HTML}{DDD8C6}%
\def\PDPad{0.2}%
\def\PDGap{\PDPad}%
\def\PDBlockWidth{1.40}%
\def\PDBlockHeight{1.40}%
\def\PDCell{0.35}%
\def\PDActionCell{0.40}%
\def\PDPredictorY{4.40}%
\def\PDDiffuserY{0.6}%
\def\PDLatentY{0.76}%
\def\PDActionY{-0.58}%
\def\PDInputX{0.92}%
\def\PDLeft{3.00}%
\def\PDOutputGap{1.20}%
\def\PDShapeGap{0.2}%
\def\PDBusOffset{-1.2}%
\def\PDActionTapX{1.92}%
\def\PDJunctionRadius{0.26}%
\def\PDRouteRadius{0.24}%
\def\PDNoGradClearance{0.2}%
\pgfmathsetmacro{\PDStrokeCm}{0.65pt/1cm}%
\pgfmathsetmacro{\PDStep}{\PDBlockWidth+\PDGap+\PDStrokeCm}%
\pgfmathsetmacro{\PDSpatialX}{\PDLeft+\PDBlockWidth/2}%
\pgfmathsetmacro{\PDTemporalX}{\PDSpatialX+\PDStep}%
\pgfmathsetmacro{\PDChannelX}{\PDTemporalX+\PDStep}%
\pgfmathsetmacro{\PDInputEast}{\PDInputX+2*\PDCell}%
\pgfmathsetmacro{\PDActionStemX}{\PDActionTapX+\PDJunctionRadius}%
\pgfmathsetmacro{\PDPredBusY}{\PDPredictorY+\PDBusOffset}%
\pgfmathsetmacro{\PDDiffBusY}{\PDDiffuserY+\PDBusOffset}%
\pgfmathsetmacro{\PDOutputCenterShift}{\PDOutputGap+2*\PDCell+\PDStrokeCm/2}%
\pgfmathsetmacro{\PDStopOffset}{\PDOutputGap/2}%
\pgfmathsetlengthmacro{\PDFrameInnerSep}{\PDPad*1cm+0.325pt}%
\newcommand{\PDTokenArray}[3]{%
  \begin{scope}[shift={#2}]
    \foreach \col/\row in {#3}{%
      \path[pd token]
        ({(\col-2)*\PDCell},{(\row-1.5)*\PDCell})
        rectangle ++(\PDCell,\PDCell);
    }
    \coordinate (#1-center) at (0,0);
    \coordinate (#1-e) at ({2*\PDCell},0);
    \coordinate (#1-w) at ({-2*\PDCell},0);
    \coordinate (#1-n) at (0,{1.5*\PDCell});
    \coordinate (#1-s) at (0,{-1.5*\PDCell});
    \coordinate (#1-east) at ([xshift=0.325pt]#1-e);
    \coordinate (#1-west) at ([xshift=-0.325pt]#1-w);
    \coordinate (#1-north) at ([yshift=0.325pt]#1-n);
    \coordinate (#1-south) at ([yshift=-0.325pt]#1-s);
  \end{scope}%
}%
\newcommand{\PDFullArray}[2]{%
  \PDTokenArray{#1}{#2}{%
    0/0,1/0,2/0,3/0,0/1,1/1,2/1,3/1,0/2,1/2,2/2,3/2}%
}%
\newcommand{\PDActionArray}[2]{%
  \begin{scope}[shift={#2}]
    \foreach \col in {0,1}{%
      \path[pd action]
        ({(\col-1)*\PDActionCell},{-\PDActionCell/2})
        rectangle ++(\PDActionCell,\PDActionCell);
    }
    \coordinate (#1-e) at (\PDActionCell,0);
    \coordinate (#1-n) at (0,{\PDActionCell/2});
    \coordinate (#1-east) at ([xshift=0.325pt]#1-e);
    \coordinate (#1-north) at ([yshift=0.325pt]#1-n);
  \end{scope}%
}%
\begin{tikzpicture}[
  x=1cm,y=1cm,
  font=\fontsize{7.4}{9}\selectfont,
  text=pdline,
  line cap=round,line join=round,
  pd label/.style={align=center,inner sep=0pt,outer sep=0pt},
  pd note/.style={pd label,font=\fontsize{6.4}{7.7}\selectfont},
  pd title/.style={pd label,font=\fontsize{8.2}{9.8}\selectfont},
  pd outline/.style={draw=pdline,line width=0.65pt},
  pd frame/.style={
    pd outline,rounded corners=2pt,
    inner sep=\PDFrameInnerSep,outer sep=0.325pt},
  pd block/.style={
    pd outline,rounded corners=2pt,
    minimum width=\PDBlockWidth cm,
    minimum height=\PDBlockHeight cm,
    align=center,inner sep=2pt,outer sep=0.325pt},
  pd token/.style={pd outline,fill=pdlatent},
  pd action/.style={pd outline,fill=pdaction},
  pd wire/.style={draw=pdline,line width=0.7pt},
  pd flow/.style={pd wire,-{Stealth[length=4.5pt,width=3.7pt]}},
  pd bus/.style={draw=pdmodulation,line width=0.6pt},
  pd modulation/.style={pd bus,-{Stealth[length=4.2pt,width=3.4pt]}}
]

\node[pd block,fill=pdspatial] (ps)
  at (\PDSpatialX,\PDPredictorY) {Spatial\\mixing\\(attention)};
\node[pd block,fill=pdtemporal] (pt)
  at (\PDTemporalX,\PDPredictorY) {Temporal\\mixing\\(GDN)};
\node[pd block,fill=pdchannel] (pc)
  at (\PDChannelX,\PDPredictorY) {Channel\\mixing\\(FFN)};

\node[pd note,anchor=south] (psshape) at ([yshift=\PDShapeGap cm]ps.north)
  {$(B\times T,N,D)$};
\node[pd note,anchor=south] (ptshape) at ([yshift=\PDShapeGap cm]pt.north)
  {$(B\times N,T,D)$};
\node[pd note,anchor=south] (pcshape) at ([yshift=\PDShapeGap cm]pc.north)
  {$(B,T,N,D)$};
\draw[pd flow] (ps.east) -- (pt.west);
\draw[pd flow] (pt.east) -- (pc.west);

\node[pd frame,fit=(ps.south west)(pc.south east)
  (psshape.north)(ptshape.north)(pcshape.north)] (pred) {};
\node[pd title,anchor=south west] (pred-title)
  at ([yshift=0.12cm]pred.north west) {Predictor};
\node[pd note,anchor=south east] (pred-layers)
  at ([yshift=0.12cm]pred.north east)
  {$\times\bigl(N_{\mathrm{masked}}+N_{\mathrm{unmasked}}\bigr)$ layers};

\PDTokenArray{masked}{(\PDInputX,{\PDPredictorY+\PDLatentY})}
  {0/2,2/2,1/1,3/1,2/0,3/0}
\node[pd label,anchor=south] at ([yshift=0.12cm]masked-north)
  {masked latent $\tilde{z}_{t-4}$};
\draw[pd flow] (masked-east) -- (pred.west |- masked-east);

\coordinate (prediction-center-pos)
  at ([xshift=\PDOutputCenterShift cm]pred.east |- pc.east);
\PDFullArray{prediction}{(prediction-center-pos)}
\node[pd label,anchor=south] at ([yshift=0.12cm]prediction-north)
  {next-latent prediction\\$\hat{z}_t$};
\draw[pd flow] (pred.east |- pc.east) -- (prediction-west);

\PDActionArray{pa}{(\PDInputX,{\PDPredictorY+\PDActionY})}
\node[pd label,anchor=south] at ([yshift=0.11cm]pa-north)
  {action chunk $A_t$};
\draw[pd flow] (pa-east) -- (pred.west |- pa-east);

\draw[pd bus]
  (\PDActionTapX,{\PDPredictorY+\PDActionY})
  arc[start angle=90,end angle=0,radius=\PDJunctionRadius cm]
  -- (\PDActionStemX,{\PDPredBusY+\PDJunctionRadius})
  arc[start angle=180,end angle=270,radius=\PDJunctionRadius cm]
  -- ({\PDChannelX-\PDJunctionRadius},\PDPredBusY);

\foreach \target in {ps,pt,pc}{%
  \draw[pd modulation]
    ([xshift=-\PDJunctionRadius cm]\target.south |- 0,\PDPredBusY)
    arc[start angle=-90,end angle=0,radius=\PDJunctionRadius cm]
    -- (\target.south);
}
\node[pd note,anchor=north]
  at (pred.center |- 0,{\PDPredBusY-0.11})
  {AdaRMSNorm modulation};

\node[pd block,fill=pdspatial] (ds)
  at (\PDTemporalX,\PDDiffuserY) {Spatial\\mixing\\(attention)};
\node[pd block,fill=pdchannel] (dc)
  at (\PDChannelX,\PDDiffuserY) {Channel\\mixing\\(FFN)};
\node[pd note,anchor=south] (dsshape) at ([yshift=\PDShapeGap cm]ds.north)
  {$(B\times T,N,D)$};
\node[pd note,anchor=south] (dcshape) at ([yshift=\PDShapeGap cm]dc.north)
  {$(B,T,N,D)$};
\draw[pd flow] (ds.east) -- (dc.west);

\node[pd frame,fit=(ds.south west)(dc.south east)
  (dsshape.north)(dcshape.north)] (diff) {};
\node[pd title,anchor=south west] (diff-title)
  at ([yshift=0.10cm]diff.north west) {Diffuser};
\node[pd note,anchor=south east] (diff-layers)
  at ([yshift=0.10cm]diff.north east)
  {$\times N_{\mathrm{diffuser}}$ layers};
\node[fit=(diff-title)(diff-layers),inner sep=0pt,outer sep=0pt]
  (diff-headers) {};

\PDFullArray{noised}{(\PDInputX,{\PDDiffuserY+\PDLatentY})}
\node[pd label,anchor=south] at ([yshift=0.12cm]noised-north)
  {noised latent $z_t^\sigma$};
\coordinate (diff-input) at (diff.west |- noised-east);
\node[pd outline,circle,fill=white,minimum size=0.34cm,
      inner sep=0pt,outer sep=0.325pt] (concat)
  at ($(noised-east)!0.5!(diff-input)$) {};
\node[pd label,font=\fontsize{6.8}{7.6}\selectfont] at (concat.center) {$\Vert$};
\node[pd note,anchor=north] at ([yshift=-0.09cm]concat.south)
  {concat\\channelwise};
\draw[pd flow] (noised-east) -- (concat.west);
\draw[pd flow] (concat.east) -- (diff-input);

\coordinate (no-grad-height)
  at ([yshift=\PDNoGradClearance cm]diff-headers.north);
\coordinate (no-grad-right-turn) at (prediction-south |- no-grad-height);
\coordinate (no-grad-left-turn) at (concat.north |- no-grad-height);
\coordinate (stopgrad)
  at ([xshift=\PDStopOffset cm]diff.east |- no-grad-height);

\draw[pd wire]
  (prediction-south)
  -- ([yshift=\PDRouteRadius cm]no-grad-right-turn)
  arc[start angle=0,end angle=-90,radius=\PDRouteRadius cm]
  -- ([xshift=0.085cm]stopgrad);
\draw[pd flow]
  ([xshift=-0.085cm]stopgrad)
  -- ([xshift=\PDRouteRadius cm]no-grad-left-turn)
  arc[start angle=90,end angle=180,radius=\PDRouteRadius cm]
  -- (concat.north);
\foreach \dx in {-0.085,0.085}{%
  \draw[pd wire]
    ([xshift=\dx cm,yshift=-0.16cm]stopgrad)
    -- ([xshift=\dx cm,yshift=0.16cm]stopgrad);
}
\node[pd note,anchor=south] at ([yshift=0.23cm]stopgrad) {no grad};

\coordinate (velocity-center-pos)
  at ([xshift=\PDOutputCenterShift cm]diff.east |- dc.east);
\PDFullArray{velocity}{(velocity-center-pos)}
\node[pd label,anchor=south] at ([yshift=0.12cm]velocity-north)
  {velocity prediction $\hat{v}^\sigma_t$};
\draw[pd flow] (diff.east |- dc.east) -- (velocity-west);

\PDActionArray{da}{(\PDInputX,{\PDDiffuserY+\PDActionY})}
\node[pd label,anchor=south] at ([yshift=0.11cm]da-north)
  {action chunk $A_t$};
\draw[pd flow] (da-east) -- (diff.west |- da-east);

\node[pd label,anchor=east] (noise) at (\PDInputEast,\PDDiffBusY)
  {noise level $\sigma$};
\draw[pd bus]
  ([xshift=0.16cm]noise.east)
  -- ({\PDChannelX-\PDJunctionRadius},\PDDiffBusY);

\draw[pd bus]
  (\PDActionTapX,{\PDDiffuserY+\PDActionY})
  arc[start angle=90,end angle=0,radius=\PDJunctionRadius cm]
  -- (\PDActionStemX,{\PDDiffBusY+\PDJunctionRadius})
  arc[start angle=180,end angle=270,radius=\PDJunctionRadius cm];

\foreach \target in {ds,dc}{%
  \draw[pd modulation]
    ([xshift=-\PDJunctionRadius cm]\target.south |- 0,\PDDiffBusY)
    arc[start angle=-90,end angle=0,radius=\PDJunctionRadius cm]
    -- (\target.south);
}
\node[pd note,anchor=north]
  at (diff.center |- 0,{\PDDiffBusY-0.11})
  {AdaRMSNorm modulation};

\end{tikzpicture}%
\endgroup%
%
    }

    \caption{\textbf{World model architecture.} The predictor takes masked
    latents as input and autoregressively predicts the latent corresponding to
    the next chunk of frames. The diffuser conditions on this prediction
    (without gradients) and parameterizes a rectified flow over the latent.
    Action embeddings are appended as input tokens to both the predictor and
    diffuser, and also modulate intermediate layers via AdaRMSNorm (along with
    an embedding of the noise level for the diffuser).\looseness-1}
    \label{fig:wm_architecture}
\end{figure*}

We apply VideoMAE-style \citep{tong2022videomae} tube masking of the predictor's
input, which serves to reduce FLOPs and memory usage during training by reducing
the number of tokens processed by the predictor. Each latent contains $12\times
20$ observation tokens from the autoencoder, which are flattened and
concatenated with 16 tokens embedding the preceding action chunk, resulting in
256 tokens per latent frame. We randomly drop a subset of 128 observation
tokens, consistent across all frames of a training video, before passing the
remaining 128 tokens as input to the predictor. We re-insert copies of a
learnable mask token at the missing positions before the last four layers of the
predictor, in order to produce a next-latent prediction at every spatial
location, trained via MSE:\looseness-1
\begin{equation}
    \hat{z}_t = \text{Predictor}(z_{<t}, A_{<t}),\qquad\mathcal{L}_\text{predictor} = \|\hat{z}_t - z_t\|^2.
\end{equation}
where $z_{<t}$ and $A_{<t}$ denote the history of latents and actions preceding
$z_t$, respectively. We note that unlike \citet{bai2026causality}, we do not
pass the entire predictor's hidden state to the diffusion model, since it can
induce a train-test gap as a result of representations downstream of the mask
tokens being present in the decoder's input during training, while no mask token
embeddings are inserted at inference time. Providing only next-frame predictions
to the diffuser mitigates this train-test gap, enabling efficient masked
training without degrading downstream generation quality.

The architecture of our predictor broadly follows TRecViT
\citep{patraucean2026trecvit}, an efficient causal video transformer
architecture which forgoes costly 3D full-sequence attention
over all video tokens, instead alternating between spatial-only attention
blocks operating independently over each frame, and temporal-only linear
recurrent blocks operating independently over each spatial location. We use
Gated DeltaNet (GDN) blocks \citep{yang2024gated} for our linear recurrent layers, due
to open-source availability of efficient training and inference kernels.

The diffuser takes as input this prediction (with gradients detached),
concatenates it channelwise to a noised latent $z_t^\sigma = (1 - \sigma) z_t +
\sigma \varepsilon$, appends its own action token embeddings, and outputs a
prediction for the velocity, $\hat{v}_t^\sigma$, minimizing an MSE loss:
\begin{equation}
    \begin{gathered}
    \hat{v}_t^\sigma =
    \text{Diffuser}(z_t^\sigma, \hat{z}_t, A_{t}, \sigma),\\
    \mathcal{L}_\text{diffuser} = \|\hat{v}_t^\sigma - (\varepsilon - z_t)\|^2
    \end{gathered}
\end{equation}
where $A_t$ denotes the four actions preceding the last frame of $z_t$. Our diffuser contains no temporal mixing, alternating between only
spatial attention layers and FFNs and parameterizing an independent flow for
each latent frame. For both the predictor and diffuser, we include various minor
architectural components inspired by the modded NanoGPT
speedrun~\citep{modded_nanogpt_2024}, such as RMSNorm, $\text{ReLU}^2$
activations for FFNs, and learnable per-head scales for attention
queries.

For action conditioning, we embed the discrete keyboard and click actions as binary
features and use a Fourier-style feature embedding for continuous mouse actions.
The embeddings for the four actions within a chunk are multiplied by
learned channelwise weights (one for each of the four actions), passed through
an FFN block, and used to modulate the intermediate representations of the model
via AdaRMSNorm \citep{crowson2024scalable}. These embeddings are also
concatenated to the input to both the predictor and the diffuser as additional
action tokens, processed identically to the latent observation tokens and
discarded before the final output projection. Further details on action
tokenization and embedding are provided in Appendix~\ref{app:action_emb}.

\section{Experiments}
We evaluate WDDQ on Minecraft, a complex video game with low-level actions and
pixel observations. Minecraft features diverse, procedurally generated open worlds with
a wide variety of items, structures, and monsters that the player can use and/or
interact with, and is commonly used as a benchmark for training world models
\citep{oasis2024, guo2025mineworld, hafner2023mastering, hafner2025training}.
We use OpenAI's VPT dataset \citep{baker2022video} featuring
around 2500 hours of 20 FPS gameplay at a resolution of $360\times640$. Due to
storage limitations, as well as the fact that it is infeasible to run even a
single training epoch on the entire dataset within 50 GPU hours, we limit
our experiments to only the higher-quality 8.x and 10.x versions of the dataset,
comprising approximately 500 hours of gameplay.\looseness-1

\subsection{Autoencoder results}\label{sec:ae_results}

For a fair comparison with prior work, we train a 128-channel autoencoder with an
overall latent dimensionality similar to that of baseline VAEs.
The autoencoder has two blocks per resolution and initially
rearranges the image into $4\times4$ patches, then
performs $2\times$ down/up-sampling between each of the four encoder/decoder
levels, resulting in $32\times$ total spatial downsampling.
From highest to lowest resolution, we use channel counts of 
384, 512, 768, and 1024.\looseness-1

Our autoencoder is trained for less than 16 hours on a single GH200, using
batches of 4 videos with 4 latent frames each. Many of our optimizer choices are
inspired by the modded-NanoGPT speedrun~\citep{modded_nanogpt_2024}. We use the
NorMuon optimizer \citep{li2025normuon} with a learning rate of 0.001 for most
matrix parameters, AdamW \citep{loshchilov2017decoupled} with a learning rate of
0.001 for non-matrix and embedding parameters and a learning rate of 0.0001 for
input/output projections. We use a (coupled) weight decay of 1e-5, corresponding
to a decoupled, AdamW-style weight decay of 0.1 for matrix and input/output
parameters and 0.01 otherwise, and train for a total of 100K steps. Full
hyperparameters are listed in Appendix~\ref{app:hyperparams}.

Considering that our autoencoder is generative in nature, we focus on
feature-based distributional metrics such as rFID and rKDD, the latter defined
as the squared Maximum Mean Discrepancy (MMD) computed using features from
DINOv2-ViT-B/14 with a polynomial kernel of degree 3, following recommendations
from \citet{stein2023exposing}. We evaluate rFID with 5K samples and rKDD with
1K samples, where each sample is a video clip of 5 frames treated as 5
independent images, resulting in 25K and 5K total images, respectively.
For baselines, we compare to the open source ViT VAE for Minecraft released by
\citet{oasis2024} as well as the HunyuanVideo-1.5 VAE
\citep{wu2025hunyuanvideo}, a modern video autoencoder trained on
significantly more diverse internet video data.\looseness-1 

As shown in
Table~\ref{tab:autoencoder_main}, our 128-channel autoencoder (WDDQ-AE c128) has
better reconstruction fidelity than the baselines at the same or higher overall
compression ratio, validating our recipe for autoencoder training.
However, we also find that there is a trade-off between fidelity and diffusability,
in which latents with higher channel counts are more difficult to diffuse from
the perspective of the world model.
In other words, the approximately $96\times$ compression ratio used by existing
works may actually be suboptimal for world models of this scale.
Indeed, we show that a 32-channel variant of our autoencoder results in higher
downstream generation quality for our world model in
Section~\ref{sec:ablations}.\looseness-1

\begin{table*}[t]
\centering

\caption{
\textbf{Autoencoder results.}
    We train high-fidelity (c128) and high-compression (c32) variants of our
    autoencoder. WDDQ-AE c128 outperforms prior video autoencoders in terms of
    reconstruction fidelity at a similar overall compression ratio, while
    WDDQ-AE c32 provides a more diffusable latent space for efficient
    world-model training with a minor fidelity degradation.
}
\label{tab:autoencoder_main}
\small
\setlength{\tabcolsep}{6pt}
\renewcommand{\arraystretch}{1.18}
\WDDQTableStyle
\begin{tabularx}{\linewidth}{l*{5}{>{\centering\arraybackslash}X}}
\toprule
\multirow{2}{*}{\textbf{Autoencoder}}
& \multicolumn{3}{c}{\textbf{Latent design}}
& \multicolumn{2}{c}{\textbf{Reconstruction}} \\
\cmidrule(lr){2-4}
\cmidrule(lr){5-6}
& \textbf{Downsample}
& \textbf{Channels}
& \textbf{Compression $\uparrow$}
& \textbf{rFID@5K $\downarrow$}
& \textbf{rKDD@1K $\downarrow$} \\
\midrule
Open Oasis VAE
& $1{\times}20{\times}20$
& $16$
& $75{\times}$
& $2.198$
& $0.103$ \\

HunyuanVideo1.5 VAE
& $4{\times}16{\times}16$
& $32$
& $96{\times}$
& $3.952$
& $0.256$ \\

\midrule
\textbf{WDDQ-AE c128}
& $4{\times}32{\times}32$
& $128$
& $96{\times}$
& $\mathbf{1.197}$
& $\mathbf{0.046}$ \\

\textbf{WDDQ-AE c32}
& $4{\times}32{\times}32$
& $32$
& $\mathbf{384{\times}}$
& $2.485$
& $0.114$ \\
\bottomrule
\end{tabularx}

\end{table*}

\subsection{World model results}\label{sec:wm_results}

We train our world model for 200K steps with a batch size of 1 and a sequence
length of 128 latent frames, corresponding to around 25 seconds of context. This
requires less than 24 hours on a single GH200. We train the world model using
the 32-channel autoencoder (WDDQ-AE c32) due to its improved modelability, and
use VideoMAE-style tube masking \citep{tong2022videomae} with a masking ratio of
50\%. We use a predictor with a depth of 28 and a diffuser with a depth of 16.
We use the same optimizer hyperparameters as for autoencoder training.

To evaluate generation quality, we randomly sample 500 pairs of starting frames
and corresponding action sequences from a held-out evaluation split of the VPT
dataset, and generate action-conditional rollouts 128 timesteps long.
We compare our model to Open Oasis \citep{oasis2024}, as well as MineWorld
\citep{guo2025mineworld}, using the default sampling hyperparameters provided in the
open-source implementations for both baselines. For Oasis, we perform 10
denoising steps with a stabilization noise level of 15, and for fairness, we
optimize Oasis's sampling implementation to cache KVs after the first denoising
step, precompute RoPE rotation matrices, and integrate with
\texttt{torch.compile} without graph breaks, significantly improving throughput
(without affecting model outputs) before measuring FPS. For MineWorld, we report
generation quality metrics with diagonal decoding disabled (maximizing fidelity)
and report FPS with diagonal decoding enabled (maximizing throughput). For WDDQ, {we sample with 10 Euler steps for the diffusion model, matching Oasis, and 8
steps for the autoencoder's diffusion decoder. We use the latent-resampling
approach described in Section~\ref{sec:method_autoencoder} for all evaluations,
right-padding inputs with null actions when applicable. This matches the same input
structure which would be available during closed-loop interactive inference.}
We measure generation quality using Fr\'echet Video Distance (FVD)
\citep{unterthiner2018towards} by dividing each sampled rollout into eight
chunks of 16 frames each, resulting in 4000 video clips. All reference and
generated clips are resized to $224\times 224$ before computing FVD, following
standard practice. We measure FPS based on end-to-end throughput, including
autoencoder decoding latency.\looseness-1

\textbf{Generation quality vs. throughput.}
As shown in Table~~\ref{tab:world_model_fvd}, WDDQ achieves an FVD of 63.4, compared with 104.9
for MineWorld and 365.1 for Open Oasis, corresponding to reductions of
39.6\% and 82.6\%, respectively. WDDQ generates at the dataset's native
$640\times360$ resolution with an end-to-end throughput of 8.81 FPS,
compared with 9.60 FPS for Oasis and 3.59 FPS for MineWorld. MineWorld
operates at a lower resolution of $384\times224$. Thus, WDDQ substantially
improves the reported generation quality while retaining throughput
close to Oasis and exceeding MineWorld's throughput.\looseness-1

\begin{table*}[t]
\centering
\small
\caption{\textbf{World model results.}
We evaluate generation quality via FVD~\citep{unterthiner2018towards},
sampling 500 autoregressive rollouts of 128 frames conditioned on starting
frames and action sequences from the VPT \citep{baker2022video} dataset.
WDDQ achieves the best generation quality while operating at the native
$640{\times}360$ resolution.}
\label{tab:world_model_fvd}
\setlength{\tabcolsep}{7pt}
\renewcommand{\arraystretch}{1.18}
\WDDQTableStyle
\begin{tabularx}{\linewidth}{l*{5}{>{\centering\arraybackslash}X}}
\toprule
\textbf{Model} 
& \textbf{Params (AE)} 
& \textbf{Params (WM)} 
& \textbf{Resolution $\uparrow$} 
& \textbf{FPS $\uparrow$}
& \textbf{FVD $\downarrow$} \\
\midrule
Open Oasis
& 229M
& 608M 
& $640{\times}360$ 
& $\mathbf{9.60}$
& 365.1 \\

MineWorld
& 146M
& 1.229B
& $384{\times}224$ 
& 3.59
& 104.9 \\

\midrule
\textbf{WDDQ} 
& 138M
& 696M 
& $640{\times}360$ 
& 8.81
& $\mathbf{63.4}$ \\  %
\bottomrule
\end{tabularx}

\end{table*}

\begin{figure*}
    \centering
    \includegraphics[width=0.99\linewidth]{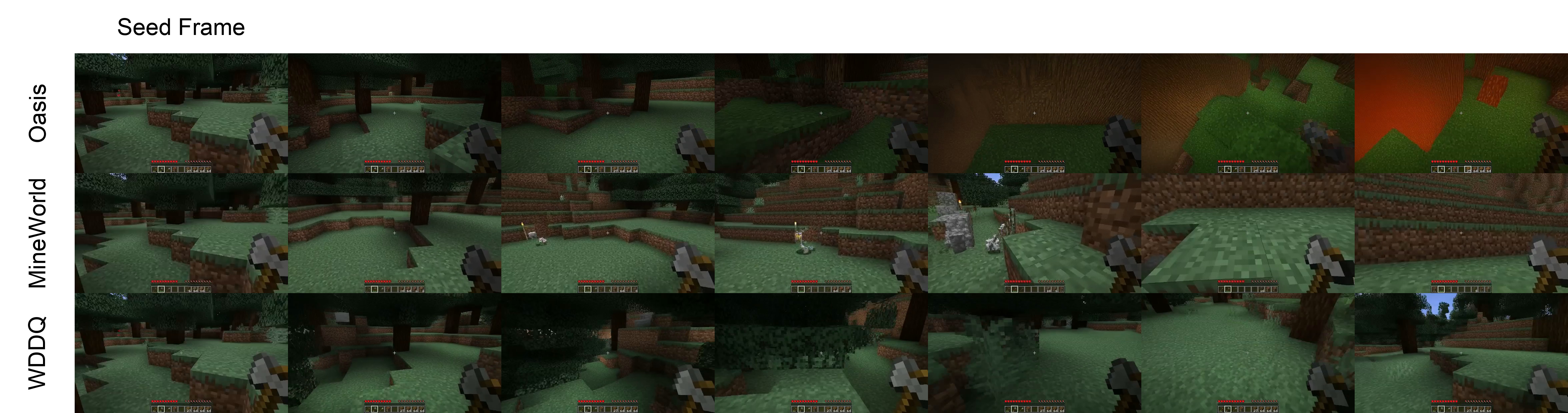} \\
    \includegraphics[width=0.99\linewidth]{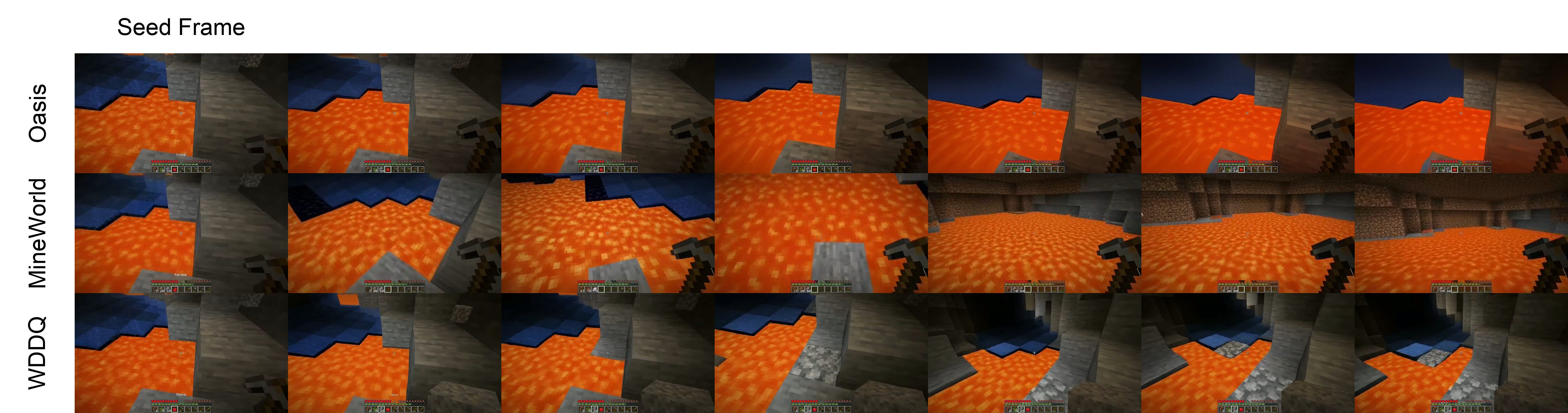} \\

    \caption{\textbf{Example rollouts.}
    Each row shows an autoregressive rollout conditioned on identical starting
    frames and sequences of input actions taken from the held-out validation
    split of our dataset.
    Oasis demonstrates significant error accumulation, while MineWorld appears
    to hallucinate random changes to the contents of the player's hotbar.}
    \label{fig:example_rollouts}

\end{figure*}

\textbf{Action controllability.}
To evaluate controllability, i.e., the faithfulness of the generations to
provided action inputs, we follow the protocol in \citet{guo2025mineworld}.
Generated rollouts are labeled with actions using the inverse dynamics model (IDM)
from VPT~\citep{baker2022video}, which are then compared with the ground-truth
input actions to compute macro-averaged F1 scores for each discrete action group
and L1 errors for mouse actions after VPT-style binning. Table~\ref{tab:controllability} shows that WDDQ achieves the best F1 scores
in all discrete categories, aside from drop actions, where it ties with the
baselines. 
WDDQ also reduces mouse L1 error from 0.534 to 0.261, a 51.1\% reduction relative to MineWorld. 

\begin{table*}[t]
\centering
\small
\caption{\textbf{Action controllability results.}
We report action controllability metrics following the evaluation protocol from
MineWorld~\citep{guo2025mineworld}, based on labels produced by the VPT
IDM~\citep{baker2022video}. WDDQ achieves the best controllability for mouse
actions and all discrete action groups, aside from drop actions, which rarely
appear in the dataset.}
\label{tab:controllability}
\setlength{\tabcolsep}{8pt}
\renewcommand{\arraystretch}{1.18}
\resizebox{0.99\linewidth}{!}{
\WDDQTableStyle
\begin{tabular}{lcccccccc}
\toprule
\multirow{2}{*}{\textbf{Model}}
& \multicolumn{7}{c}{\textbf{Discrete Actions (F1 Score) $\uparrow$}}
& \multirow{2}{*}{\textbf{Mouse (L1) $\downarrow$}} \\
\cmidrule(lr){2-8}
& \textbf{Fwd/Back} 
& \textbf{Left/Right} 
& \textbf{Sprint/Sneak} 
& \textbf{Use} 
& \textbf{Attack} 
& \textbf{Jump}
& \textbf{Drop} \\
\midrule
Open Oasis
& 0.615 & 0.584 & 0.598 & 0.610 & 0.607 & 0.711 & 0.500 & 0.597 \\

MineWorld
& 0.845 & 0.825 & 0.816 & 0.684 & 0.811 & 0.869 & 0.500 & 0.534 \\

\midrule
\textbf{WDDQ} 
& $\mathbf{0.895}$
& $\mathbf{0.852}$
& $\mathbf{0.820}$
& $\mathbf{0.785}$
& $\mathbf{0.933}$
& $\mathbf{0.896}$
& 0.500
& $\mathbf{0.261}$ \\
\bottomrule
\end{tabular}
}

\end{table*}

\textbf{Qualitative comparisons.}
Figure~\ref{fig:example_rollouts} illustrates qualitative model differences in forest and cave rollouts
conditioned on identical starting frames and action sequences. Oasis
exhibits error accumulation, while MineWorld introduces changes to the
player's hotbar. In the cave example, MineWorld's camera movement does
not follow the input mouse action, and WDDQ is the only evaluated model
that correctly depicts the player placing a block. These examples
illustrate both visual consistency and action following beyond the
aggregate metrics. Additional rollout examples are provided in Appendix~\ref{app:qualitative_examples}.\looseness-1

\textbf{Training cost.}
The two WDDQ training stages require less than 16 GH200 hours for the
autoencoder and less than 24 GH200 hours for the world model. Their
combined training time is therefore less than 40 GH200 hours, within
the 50-GPU-hour budget. Both stages are trained from scratch, with a
pretrained network used only to compute the autoencoder's LPIPS loss.

Although MineWorld \citep{guo2025mineworld} does not report a wall-clock
training time, we can estimate its overall training FLOPs based on the reported
model architecture and training configuration. MineWorld trains a 1.2B-parameter
autoregressive transformer for 200K steps with sequences of 5,376 tokens on 32
A100 GPUs. Because its global batch size is not reported, we conservatively
assume that MineWorld was trained on only one sequence per batch per GPU, which
corresponds to around 34.4B training tokens. This gives a lower bound of 248
EFLOPs for training the MineWorld world model, based on the standard $6ND$
estimate. Unfortunately, MineWorld does not provide training details for its
VQGAN tokenizer.\looseness-1

For WDDQ, the same $6ND$ estimate gives around 18.4 EFLOPs, taking predictor
masking into account. (We use separate $6ND$ estimates for the unmasked and masked portions of the model,
with $D$ halved for the masked portion.)
Thus, even under assumptions favorable to MineWorld, WDDQ’s world model training
requires less than 8\% as many FLOPs as that of MineWorld.

Training details for Oasis \citep{oasis2024} are not publicly
available. DreamerV4~\citep{hafner2025training} did not release model
checkpoints, and there is no standardized evaluation protocol for the metrics
they report. We therefore cannot reliably compare training costs with Oasis or
directly evaluate DreamerV4 under our protocol. However, DreamerV4 does report
training on 256 to 1024 TPUv5p, indicating that its training recipe also
required significant compute.\looseness-1
\begin{table}[!t]
\centering
\small
\caption{\textbf{World model architecture ablations.}
We compare generation quality and macro-averaged action controllability
for WDDQ and variants without predictor masking, with a single unified
transformer, and with a 128-channel rather than 32-channel autoencoder.
We also report estimated total training FLOPs and inference FLOPs per
generated frame using 10 Euler steps.\looseness-1}
\label{tab:wm_ablations}
\setlength{\tabcolsep}{6pt}
\renewcommand{\arraystretch}{1.18}
\WDDQTableStyle
\begin{tabular*}{\linewidth}{@{\extracolsep{\fill}}lcccc@{}}
\toprule
\textbf{Variant}
& \shortstack{\textbf{Train} \\\textbf{FLOPs $\downarrow$}}
& \shortstack{\textbf{Infer} \\\textbf{FLOPs $\downarrow$}}
& \textbf{FVD $\downarrow$}
& \shortstack{\textbf{Action}\\ \textbf{F1 $\uparrow$}} \\
\midrule
WDDQ
& $1.85 \times 10^{19}$
& $1.27 \times 10^{12}$
& 63.4
& 0.812 \\

\addlinespace[3pt]
{Diffuser gradient} {backpropagation}
& {$1.85 \times 10^{19}$}
& {$1.27 \times 10^{12}$}
& {54.2}
& {0.807} \\

\addlinespace[3pt]
No predictor tube masking
& $2.37 \times 10^{19}$
& $1.24 \times 10^{12}$
& 64.9
& 0.819 \\

\addlinespace[3pt]
Non-separable architecture
& $1.58 \times 10^{19}$
& $2.06 \times 10^{12}$
& 87.0
& 0.795 \\

\addlinespace[3pt]
c128 autoencoder instead of c32
& $1.85 \times 10^{19}$
& $1.27 \times 10^{12}$
& 85.6
& 0.800 \\
\bottomrule
\end{tabular*}

\end{table}

\subsection{Ablations}\label{sec:ablations}
We ablate various components of our world model architecture, showing results in
Table~\ref{tab:wm_ablations}. All models are trained with the same number of steps,
with the dataset and optimizer held constant.
First, we train a variant of our model with gradients from the diffuser backpropagated
to the predictor. This variant achieves better FVD compared to the model with
gradients detached, but also demonstrates poorer action controllability. 
We note that it is no longer possible to train the predictor and diffuser separately
for this variant.
Since predictor parameters now receive gradients from both the prediction and diffusion losses,
this approach also introduces a new hyperparameter for the weight of the
diffusion loss relative to the predictor loss.
For simplicity, we recommend the main configuration of WDDQ without
backpropagating diffuser gradients, but the optimal choice likely depends on
hyperparameter tuning budget and the importance of controllability relative to
visual fidelity.\looseness-1

Second, we train a variant of our model without tube masking in the predictor.
We reduce the number of predictor layers from 28 to 24 in order to prevent
out-of-memory errors during training.
This variant performs a full forward pass with all tokens during training,
significantly increasing overall training FLOPs. We find that this variant achieves
similar downstream performance despite higher training compute, validating
predictor tube masking as an effective method for improving training
efficiency.
Third, we train a variant that uses a single, unified transformer with 24
layers instead of separate predictor and diffuser components. This variant is
significantly more expensive than the separable architecture during inference,
since each denoising step requires a forward pass through the entire model
rather than only the diffuser beyond the first step. We find that this variant
also has poor generation quality. 
Fourth, we compare our model to a variant
trained using the 128-channel autoencoder. We find that this variant results in
worse overall generation quality than the 32-channel version, likely due to
higher-dimensional latents being more difficult to model accurately.

\subsection{{Temporal consistency experiments}}
\begin{wraptable}{r}{2.31in}\vspace{-\intextsep}
\color{black}

\centering
\small
\captionsetup{font=small,skip=5pt}
\caption{\textbf{Temporal consistency.} LPIPS on rollouts with revisits.}
\label{tab:temporal_consistency}
\setlength{\tabcolsep}{6pt}
\renewcommand{\arraystretch}{1.18}
\WDDQTableStyle
\begin{tabularx}{\linewidth}{@{}l>{\raggedleft\arraybackslash}X@{}}
\toprule
\textbf{Model}
& \textbf{LPIPS $\downarrow$} \\
\midrule
Oasis
& 0.5548 \\
MineWorld
& 0.4849 \\
\midrule
WDDQ
& \textbf{0.4619} \\
\bottomrule
\end{tabularx}
\end{wraptable}
\begingroup
\color{black}
We evaluate the temporal consistency of Oasis, MineWorld, and WDDQ by providing
each model a context of ground-truth input frames, then rolling out conditional
on that context and measuring the distance between that rollout and the
ground-truth continuation. To upweight the importance of temporal consistency
for this evaluation (as opposed to generation quality more broadly), we filter
for contexts in which the corresponding continuation `revisits' parts of the
scene visible in the context frame.\looseness-1
We define `revisits' based on known camera positional information. The Minecraft
contractor dataset~\citep{baker2022video} has known camera FOV and provides metadata about player
positions and rotations, so we can determine whether any given part of the scene
was visible in a previous frame, ignoring occlusion. (This metadata was not used
during model training, only during this evaluation.) We define a pixel location
in a given frame to be a `revisit' if the query point a fixed distance away from
the camera plane (which we heuristically select to be 4 blocks) that projects
onto that pixel location was visible in a context frame up to a maximum distance
of 10 blocks from the camera, and was not visible in the previous frame.
(Excluding locations visible in the previous frame prioritizes trajectories that
require recalling distant memories, rather than simply repeating the previous
frame.) We then sample 500 random clips in our dataset and filter for the top
10\% of these clips based on the average number of revisited points. We use 32
frames of context and rollout each model for 96 frames. The average LPIPS
between the generated frames and the ground-truth frames over the filtered clips
is reported in Table~\ref{tab:temporal_consistency}. WDDQ achieves better LPIPS
than both Oasis and MineWorld on this evaluation.
\par
\endgroup

\color{black}
\section{Conclusion}

In this work, we introduce a computationally efficient recipe for training world
models from scratch. By leveraging a highly compressed latent space with a
high-fidelity diffusion decoder, as well as an efficient world model
architecture based on masked next-frame prediction and prediction-conditioned
diffusion, we train our world model, WDDQ, in under 50 GPU hours while
outperforming open-weight Minecraft world models in terms of generation quality
and action controllability.
Of course, generations for world models of this scale remain imperfect. At
larger scales, training on higher-dimensional latent spaces could lead to
improved visual fidelity. Future work could also explore improved methods for
maintaining consistency across long temporal horizons. 
Regardless, this work
demonstrates that expressive diffusion world models can be trained at a smaller
scale than demonstrated in prior work, and we hope that insights from our
training recipe can be broadly useful for improving the efficiency of world
model training in general.\looseness-1

% \acknowledgments
% We would like to thank Ollin Boer Bohan and Stefan Andreas Baumann for the valuable
% ideas and feedback they provided during this project. Funding acknolwedgment to be added.

\bibliography{biblio}
\bibliographystyle{plainnat}

\clearpage
\appendix

\section{Autoencoder details}\label{app:ae}

As described in Section~\ref{sec:method_autoencoder}, our autoencoder involves a
chunkwise, hierarchical encoder which takes as input a chunk of four frames of
shape $(4, 360, 640, 3)$ and outputs a latent of shape $(12, 20, C)$ where $C$
is either 32 or 128, depending on the desired trade-off between latent
diffusability and reconstruction quality. Initially, we pad the input (using the
``symmetric'' strategy, which pads with a reflection of the image including a
repeat of the value on the edge) to $(384, 640)$ and perform a $4\times4\times4$
patchify (spatially and temporally). Between each level of the hierarchy, we
downsample by applying a $2\times2$ space-to-channel rearrange and linearly
projecting the result (equivalently, performing a $1\times1$ convolution) to the
dimensionality of the next level of the hierarchy. (We note that this can be
equivalently implemented via a convolution with a $2\times2$ kernel and
$2\times2$ stride, without a bias.) From highest to lowest resolution, the
levels of our hierarchy have residual stream dimensionalities of 384, 512, 768,
and 1024.

Our decoder, a pixel diffusion model, takes as input the $(360, 640, 3)$
current noised frame (padded to $640\times384$) and conditions on the $(12, 20,
C)$ latent, the $(360, 640, 3)$ previous frame, the current noise level $\sigma
\in [0, 1]$, as well as the index $i \in \{0, 1, 2, 3\}$ of the current frame
within the chunk, to produce a $(360, 640, 3)$ prediction. Our decoder
itself has an encoder-decoder architecture which is broadly similar to
HDiT~\citep{crowson2024scalable}. To avoid confusion, we refer to the encoder
that produces latents as the `latent encoder', and the encoder/decoder halves
of the pixel diffusion decoder itself as the `decoder's downsampling branch' and
the `decoder's upsampling branch', respectively. The decoder's downsampling
branch is nearly architecturally identical to the latent encoder. There are only
two differences: the first is that the initial linear projection following the
latent encoder's patchify has an input dimensionality of 192 (corresponding to
the 3 RGB channels of the $4\times4\times4$ patch of the input chunk) while the
patchify of the decoder's downsampling branch has half the input dimensionality,
at 96 (corresponding to the concatenation of the 3 RGB channels of the
$4\times4$ patch of the current noised frame and the 3 RGB channels of the
$4\times4$ patch of the previous frame). The second difference is that the
RMSNorm layers at the beginning of each block use standard learnable affine
weights in the latent encoder, but are replaced with AdaRMSNorm blocks in the
decoder's downsampling branch, where they are adaptively modulated depending on $\sigma$ and
$i$. The decoder's upsampling branch is essentially the exact inverse of the
downsampling branch. HDiT-style~\citep{crowson2024scalable} skip connections
with learned linear interpolation weights pass the hidden states at the end of
each level of the decoder's downsampling branch to the corresponding level of the decoder's
upsampling branch.\looseness-1

A common approach to normalize the latent space of an autoencoder for diffusion
model training is to compute the per-channel mean and standard deviation of the
latents over the dataset, and normalize/denormalize the inputs/outputs of the
diffusion model, respectively. For simplicity, we add a regularization term,
$\mathcal{L}_\text{reg}$, which directly encourages the latents to be mean 0,
and omit separate normalization for the diffusion model entirely.
This has some similarities to the typical gaussian-KL loss applied during VAE
training, though unlike typical KL regularization, we would like to enforce zero
per-channel mean over the dataset, rather than encourage the
latents of each individual sample to be near zero. To achieve this,
we simply track a per-channel EMA of the latents, $\mu_z \in \mathbb{R}^C$,
and we add a loss term penalizing the dot product of $\mu_z$
with the latents of the current video batch, clamped to be nonnegative:
$\mathcal{L}_\text{reg} = [\langle \mu_z, z \rangle]_+$ where the inner product
is an average over all $(B, T, H, W)$ latents. After computing the loss, the EMA
$\mu_z$ is updated, $\mu_z = (1 - \gamma_\text{reg}) \mu_z +
\gamma_\text{reg}\;\text{mean}(z)$, where once again, the mean is taken over all
$(B, T, H, W)$ elements of a batch.

\section{Action embedding details}\label{app:action_emb}

We tokenize each Minecraft action into an 18-dimensional binary `keyboard'
action, a 2-dimensional binary `click' action, and a 2-dimensional continuous
`mouse' action. The 18 keyboard dimensions correspond to the `forward', `back',
`left', `right', `sprint', `sneak', `jump', `inventory', and `ESC' actions,
following the terminology used in VPT, along with 9 hotbar actions. We exclude
remaining keyboard actions, such as `drop', `pickItem', and `swapHands', since
they appear extremely rarely in the training dataset. The `click' actions
correspond to `attack' and `use'. The keyboard and click actions are
concatenated and encoded as a binary vector of length 20, which we pass through
a simple linear projection. We embed the continuous mouse action (also known as
the `camera' action in VPT) using Fourier features. First, we apply symlog
scaling~\citep{hafner2023mastering} to the magnitude of the 2D mouse action
(rather than applying symlog to each dimension independently, which would not be
a rotationally symmetric operation). Next, we take the dot product of the scaled
mouse action with a fixed set of 256 frequency vectors in $\mathbb{R}^2$. We use
a deterministic set of frequency vectors, where the $i$th vector,
$i \in \{0,1,\ldots,255\}$, has magnitude
\(\omega_i = \omega_\text{min} (\omega_\text{max} / \omega_\text{min}) ^ {i / 255}\)
and direction $i\,\Delta\theta$, where $\Delta\theta$ is a fixed angular spacing.
We use $\omega_\text{min} = 0.20, \omega_\text{max} = 20.0$, and take
$\Delta\theta$ to be $\pi/\phi$ where $\phi$ is the golden ratio,
following recommendations in~\citet{xiong2025ndrope}. We take the sine and
cosine of each of the dot products and concatenate them, resulting in a
512-dimensional Fourier embedding, which we then pass through a linear
projection.

Since the latent space of our autoencoder is temporally compressed, each latent corresponds
to four timesteps of actions. For AdaRMSNorm modulation, we multiply each of the
keyboard and mouse action embeddings by a learned per-channel weight, distinct
for each of the four timesteps, before averaging to obtain a single vector for
the entire latent frame. We also perform action conditioning by appending action
tokens to the spatial input tokens. These action tokens are also constructed by
multiplying each of the four keyboard and mouse action embeddings with separate
per-channel weights, distinct for each timestep. Our autoencoder outputs 240
spatial tokens, so we produce 16 action tokens for the sake of passing an even
256 tokens as input to the world model. Thus, we use 2 learnable weights for
each of the four button actions and four mouse actions, mapping the 8
embeddings to 16 tokens.\looseness-1

\begin{fullwidth}
\section{Hyperparameters}\label{app:hyperparams}
\subsection{Autoencoder hyperparameters}
\begingroup
\fontsize{9}{10.6}\selectfont
\setlength{\tabcolsep}{8pt}
\renewcommand{\arraystretch}{0.87}
\WDDQTableStyle
\rowcolors{1}{IllinoisBlue!4}{white}
\begin{tabularx}{\linewidth}{@{}>{\raggedright\arraybackslash}p{0.44\linewidth}>{\raggedright\arraybackslash}X@{}}
\toprule
token counts & [(96, 160), (48, 80), (24, 40), (12, 20)] \\
\# blocks & [2, 2, 2, 2] \\
channels  & [384, 512, 768, 1024] \\
block types & [conv, conv, attn, attn] \\
MLP expand & 2 \\
attn head dim & 64 \\
GGRoPE $\omega_\text{min}, \omega_\text{max}$ & 0.20, 20.0 \\
GGRoPE prop.\ zero freqs & 0.125 \\
\midrule
latent noise shift $s$ & 0.1 \\
LPIPS weight $\lambda_\text{LPIPS}$ & 0.05 \\
Regularizer weight $\lambda_\text{reg}$ & 0.001 \\
Regularizer EMA $\gamma_\text{reg}$ & 0.01 \\
\midrule
training steps & 100,000 \\
batch size & 4 \\
sequence length & (1 + 12) RGB / 4 latent frames \\
\midrule
NorMuon lr & 0.001 \\
AdamW lr (embeddings) & 0.001 \\
AdamW lr (scalars) & 0.001 \\
AdamW lr (in/out projs) & 0.0001 \\
NorMuon $\beta_1, \beta_2$ & 0.95, 0.99 \\
AdamW $\beta_1, \beta_2$ & 0.95, 0.99 \\
lr schedule & constant + linear cooldown \\
lr warmup & none \\
lr cooldown start & 50,000 \\
weight decay (coupled) & 1e-5 \\
\bottomrule
\end{tabularx}
\endgroup
\end{fullwidth}
\begin{fullwidth}
\subsection{World model hyperparameters}
\begingroup
\fontsize{9}{10.6}\selectfont
\setlength{\tabcolsep}{8pt}
\renewcommand{\arraystretch}{0.87}
\WDDQTableStyle
\rowcolors{1}{IllinoisBlue!4}{white}
\begin{tabularx}{\linewidth}{@{}>{\raggedright\arraybackslash}p{0.44\linewidth}>{\raggedright\arraybackslash}X@{}}
\toprule
predictor masked \# blocks $N_\text{masked}$ & 24 \\
predictor unmasked \# blocks $N_\text{unmasked}$ & 4 \\
diffuser \# blocks $N_\text{diffuser}$ & 16 \\
predictor masking ratio & 50\% \\
MLP expand & 4 \\
attn head dim & 64 \\
GDN head dim & 128 \\
GGRoPE $\omega_\text{min}, \omega_\text{max}$ & 0.20, 20.0 \\
GGRoPE prop.\ zero freqs & 0.25 \\
\midrule
training steps & 200,000 \\
batch size & 1 \\
sequence length & (1 + 508) RGB / 128 latent frames \\
tokens per frame $N$ & 256 (240 latent + 16 action) \\
\midrule
NorMuon lr & 0.001 \\
AdamW lr (embeddings) & 0.001 \\
AdamW lr (scalars) & 0.001 \\
AdamW lr (in/out projs) & 0.0001 \\
NorMuon $\beta_1, \beta_2$ & 0.95, 0.99 \\
AdamW $\beta_1, \beta_2$ & 0.95, 0.99 \\
lr schedule & constant + linear cooldown \\
lr warmup & none \\
lr cooldown start & 100,000 \\
weight decay (coupled) & 1e-5 \\
\bottomrule
\end{tabularx}
\endgroup
\end{fullwidth}

\section{Dataset details}\label{app:dataset}

Our dataset is based on the open-source
\href{https://github.com/openai/Video-Pre-Training/blob/fb373d30d2aea8651597214a05004088faec955a/data_loader.py}{implementation}
in VPT's~\citep{baker2022video} GitHub repository.
In our implementation, we include several minor bug fixes and modifications
related to dataset preprocessing:
(1) The VPT implementation rounded actions to the nearest integer
as a result of initializing null actions during tokenization with an
integer-dtype NumPy array, resulting in a small amount of precision loss. We
store mouse actions as floating-point values, removing this rounding.
(2) We include runs of null actions up to three timesteps long rather than
filtering out all null actions. This ensures that null action inputs during
inference are in-distribution, while still filtering out most completely
static data.
(3) The VPT implementation's detection of hotbar actions with scroll wheel
inputs resulted in actions delayed by one timestep. These types of hotbar
actions were also not properly detected as non-null actions, which may
occasionally result in them being dropped from the dataset due to null
action filtering. We add both types of hotbar actions to the non-null
detection and fix the timestep offset for scroll actions.
(4) Many episodes in which the contractor starts a new world are almost
completely black for a few frames at the beginning of the episode. To
reduce their occurrence in our training data, we simply remove the first 10
frames from any episode in which the `serverTick' field indicates that the
episode is a new world.
(5) We concatenate adjacent videos from the same `contractor session'
(based on the session ID information in the episode paths) into contiguous
trajectories, and drop all trajectories shorter than 512 RGB frames.

\section{Additional Qualitative Examples}
\label{app:qualitative_examples}

\begin{figure*}[!htbp]
    \centering
    \includegraphics[width=\linewidth]
        {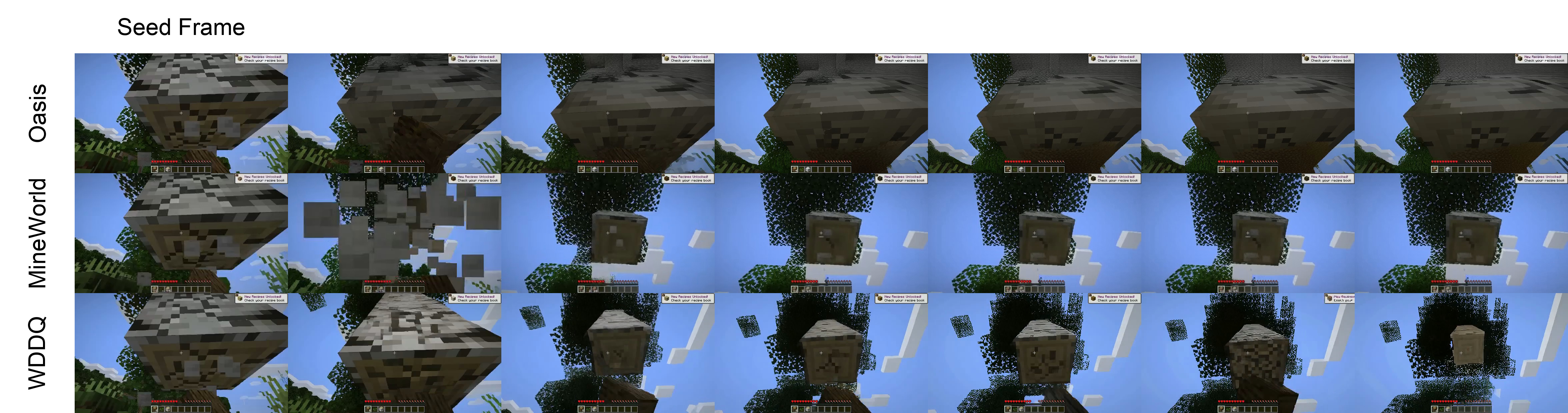}
    \par\vspace{3pt}

    \includegraphics[width=\linewidth]
        {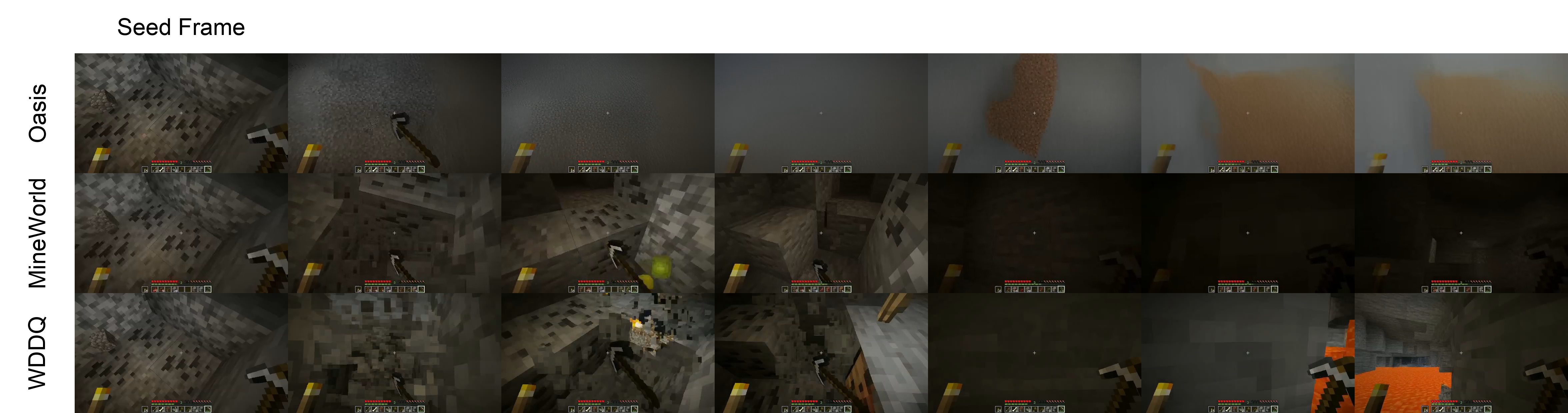}
    \par\vspace{3pt}

    \includegraphics[width=\linewidth]
        {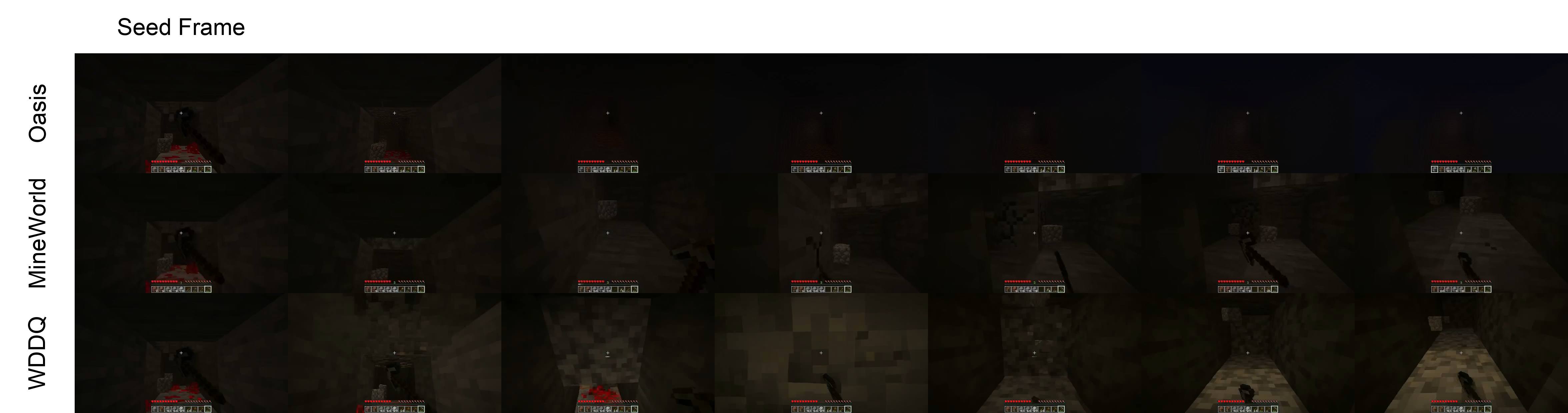}
    \par\vspace{3pt}

    \includegraphics[width=\linewidth]
        {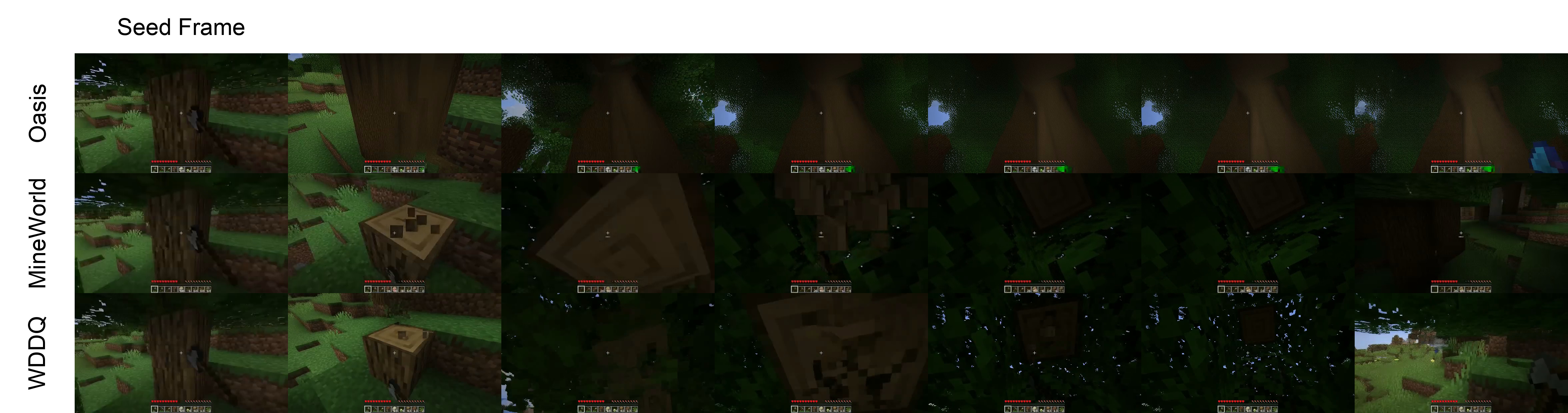}

    \caption{\textbf{Additional rollouts in forest and cave scenes.}
    From top to bottom, the four examples show a scene with birch trees,
    a torch-lit cave, a dark underground passage, and a scene with oak trees.
    From top to bottom, the rows of each sample correspond to Oasis, MineWorld,
    and WDDQ. The first column shows the shared seed frame, and subsequent
    columns show uniformly spaced frames generated via autoregressive rollout.
    Within each example, all generations are conditional on the same input action sequence.\looseness-1
    }
    \label{fig:additional_rollouts_natural}
\end{figure*}

\begin{figure*}[!htbp]
    \centering
    \includegraphics[width=\linewidth]
        {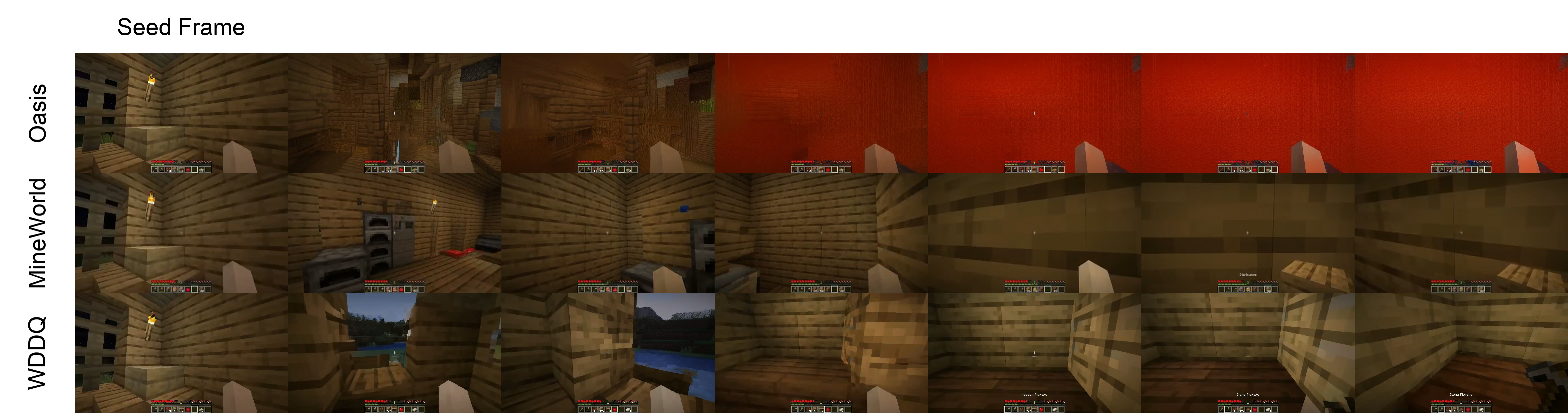}
    \par\vspace{3pt}

    \includegraphics[width=\linewidth]
        {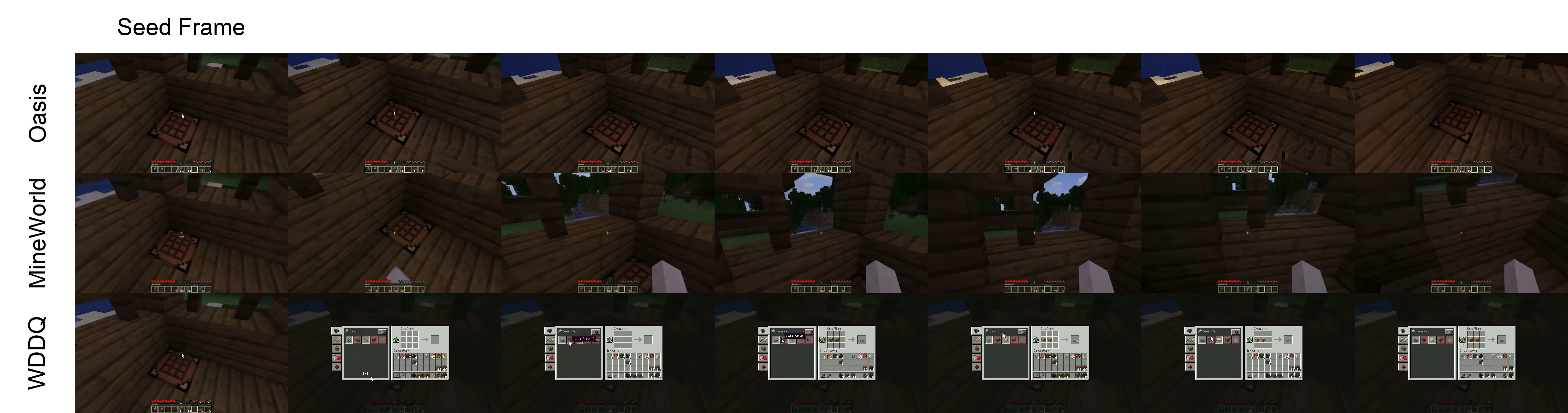}
    \par\vspace{3pt}

    \includegraphics[width=\linewidth]
        {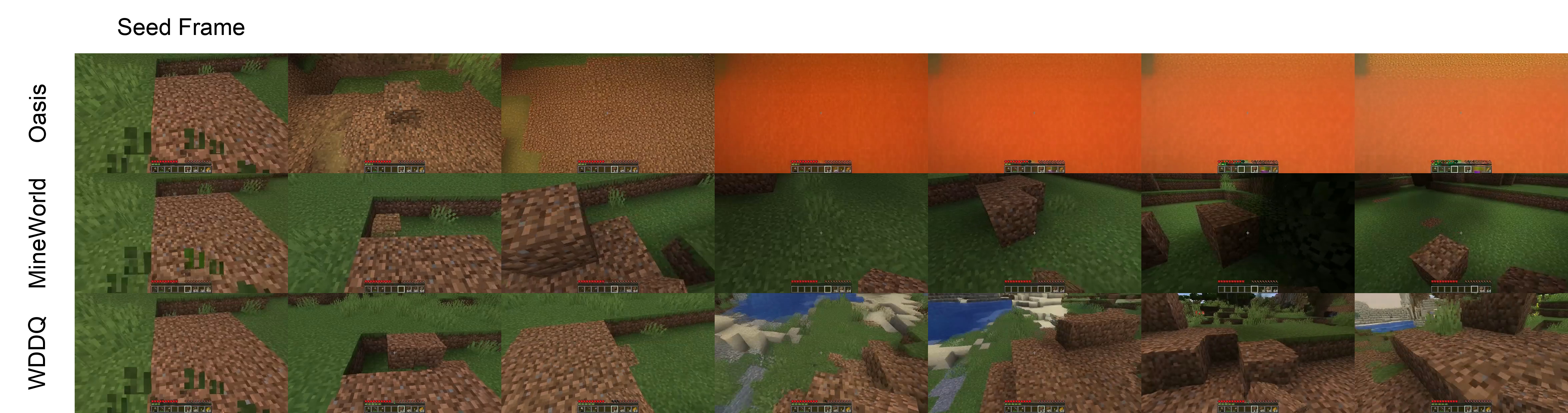}
    \par\vspace{3pt}

    \includegraphics[width=\linewidth]
        {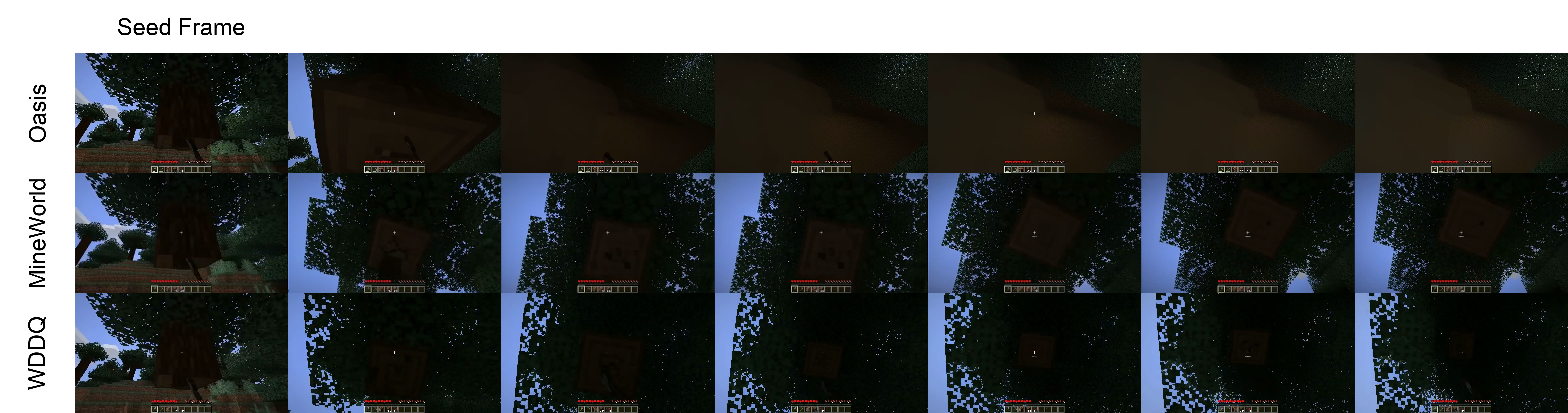}

    \caption{\textbf{Additional rollouts across indoor and outdoor
    environments.} From top to bottom, the four examples show a wooden interior,
    a scene with a crafting table, outdoor terrain, and a tree canopy.
    From top to bottom, the rows of each sample correspond to Oasis, MineWorld,
    and WDDQ. The first column shows the shared seed frame, and subsequent
    columns show uniformly spaced frames generated via autoregressive rollout.
    Within each example, all generations are conditional on the same input
    action sequence.\looseness-1}
    \label{fig:additional_rollouts_interactions}
\end{figure*}

Figures~\ref{fig:additional_rollouts_natural}
and~\ref{fig:additional_rollouts_interactions} compare additional
128-frame rollouts from Oasis, MineWorld, and WDDQ. For each example,
all three models receive the same starting frame and action sequence
sampled randomly from the held-out validation split of our dataset.\looseness-1

Figure~\ref{fig:additional_rollouts_natural} illustrates differences
in the evolution of scene appearance across the generated rollouts.
In the first and fourth examples, Oasis fails to accurately
model the dynamics of the player breaking the log,
whereas MineWorld and WDDQ accurately model the effects of the player's actions
on the surrounding environment. In the second example, Oasis fails to preserve
much of the cave's visible structure, producing largely featureless gray or
orange regions. MineWorld and WDDQ both preserve the visual coherence of the
blocks and items in the scene, though WDDQ demonstrates higher diversity
in the generated rollouts, generating a view of a lava lake as the player turns
around.\looseness-1

Figure~\ref{fig:additional_rollouts_interactions} provides further
comparisons across different environments and interaction types.
The outputs of Oasis tend to collapse quickly, replacing much of the visible
scene with nearly uniform red or orange regions.
WDDQ and MineWorld retain recognizable walls, doorways, and terrain throughout
the displayed frames, though MineWorld lacks the capability of generating GUI
elements such as inventories, while hallucinating seemingly random changes
to the contents of the player's hotbar in many samples.\looseness-1

{
\clearpage\section{Action controllability validation}
To validate the accuracy of the IDM-based action controllability metric used in
Section~\ref{sec:wm_results}, we compare its outputs to those provided by a VLM
judge, Qwen3-VL-32B-Instruct~\citep{bai2025qwen3}. An example prompt is
provided below:
}
{\scriptsize
\begin{Verbatim}[breaklines,formatcom=\color{black}]
Here are two short Minecraft gameplay videos, and the player's controls by time from the start of each video:
- 0.00-0.10 s: move forward (W), sprint, turn right 3°
- 0.10-0.30 s: move forward (W), sprint, jump, turn right 4°, look up 1°
- 0.30-0.50 s: move forward (W), sprint
- 0.50-0.60 s: attack / mine (left click), look down 5°
- 0.60-0.70 s: attack / mine (left click)

Video A: {video}
Video B: {video}

Which video follows the controls more faithfully? Judge only whether what happens on screen matches the controls: movement keys move the player, turning and looking rotate the view, jumping briefly lifts the view, attacking swings the arm or breaks blocks, and using places blocks or uses items. Ignore visual quality. Answer with a single letter, A or B.
\end{Verbatim}
}
{
To account for positional bias, we prompt twice per video segment, swapping the
order of video A and video B. We then take the majority vote across
non-overlapping 16-frame windows, resized to a resolution of $160\times 288$, as
the preference annotation for a 128-frame rollout. We find that in pairwise
comparisons between models, the VLM’s keyboard-action preference agrees with the IDM’s relative
ranking for discrete-action F1 in approximately 85\% of sampled rollouts.
Both metrics prefer WDDQ over Oasis in at least 96\% of sampled rollouts, and
both prefer WDDQ over MineWorld in about 56\% of sampled rollouts, validating
the improved action-controllability of WDDQ relative to baselines.\looseness-1
}
\end{document}